\documentclass{article}
\usepackage[preprint]{icwm}
\makeatletter\@anonymousfalse\makeatother
\usepackage[T1]{fontenc}
\usepackage[utf8]{inputenc}
\usepackage{microtype}
\usepackage{amsmath,amssymb}
\usepackage{booktabs,graphicx,xcolor}
\usepackage{enumitem,needspace}
\setlist{itemsep=1pt,parsep=0pt,topsep=3pt}
\usepackage{tikz}
\usetikzlibrary{positioning,arrows.meta}
\usepackage[colorlinks,allcolors=blue!50!black]{hyperref}

\newcommand{\ci}[2]{[\ensuremath{#1},\,\ensuremath{#2}]}

\newcommand{\finding}[1]{\par\smallskip\noindent\textbf{#1}}

\title{Closer is not always better:\\
evaluating latent predictions for video world models}
\author{Alessandro Rozza\thanks{Corresponding author. Code, result files and trained checkpoints:
\url{https://drive.google.com/drive/folders/1tGo6phL2oHCVipxtvh-4PuvCQik-Y0Yi}}, Davide Mambelli, Juri Taresch, Lass Najmuldeen, Steven Motta\\[4pt]
distributed cognition\\[2pt]
\texttt{\{alessandro,davide,juri,lass,steven\}@distributed.inc}}

\begin{document}
\maketitle

\begin{abstract}
When does a smaller error in latent space not indicate a better video forecast? We study
V-JEPA~2, frozen and fine-tuned, and train DINO-Foresight on each of three video datasets. On
Something-Something~v2, a constant shared by all videos and V-JEPA~2 have nearly the same
relative error under the training loss (0.77 and 0.76). Using the same distance to rank
five continuations from videos with similar prefixes, they retrieve the correct one in
9.9\% and 87.1\% of cases, respectively. The constant also nearly matches the predictor's
error in the V-JEPA~2 anticipation setting on Kinetics-400. There, V-JEPA~2 usually selects the same candidate for near and far requests, although on jointly encoded targets even a constant fitted per horizon identifies the requested one in 81\% of cases.
On Diving48, lower error tracks higher accuracy in retrieving the requested frame across
checkpoints in each of two DINO-Foresight training runs, with both metrics averaged over
six forecast steps. However, across objectives, adding temporal-margin and variance penalties raises error while improving within-video retrieval for both models, so lower error does not imply better horizon identification. Finally, we estimate full-clip tokens from two frames and give the same estimates to two frozen classifiers. On Something-Something~v2, the lowest-error estimate ranks first for a linear head but last for an attentive probe, whose accuracy falls from 38\% to 5\%. We recommend comparing forecasts with a constant baseline, testing whether they distinguish horizons within a video, and evaluating them with their intended reader.
\end{abstract}

\section{Introduction}
\label{sec:intro}

Latent world models predict how an environment evolves in representation space and can
condition their forecasts on actions \citep{lecun2022path}. Distance to the representation
of the observed future is a natural criterion, measurable on unlabeled
video with the training encoder and loss. When one forecast is closer to the
observed future than another, what can we infer about what it has captured?

In a diving clip, static cues such as the pool and diver may be enough to identify a continuation
among videos filmed elsewhere. Both may be present before and after the diver enters the
water. A forecast could pick the right video at either horizon
while favoring the same segment twice. Averaging over calibration videos provides a
further control. Its error measures how closely a forecast can match future tokens without
seeing the video at all.

We study action-free forecasting with V-JEPA~2 \citep{assran2025vjepa2}, frozen as released
and with its predictor fine-tuned, and with DINO-Foresight \citep{karypidis2025dinoforesight}
trained separately on three datasets. Latent video predictors are pretrained and
validated on unlabeled video before any action-conditioned training, and our evaluation targets
that stage; whether the checks we propose also predict planning performance is left open
(Section~\ref{sec:limits}).
We first compare each forecast's error with its ability to retrieve the correct video.
We then ask for different futures of the same video and test whether each forecast identifies
the requested horizon, and train both predictors with temporal-margin and variance
penalties added to their loss. Finally, we measure whether a predicted future helps recognize the
action. To isolate the contribution of the classifier, we also estimate full-clip tokens
from fewer frames and give the same estimates to two frozen readers.

Our constant baseline nearly matches V-JEPA~2's loss on SSv2 despite a 77-point gap
in retrieval. The frozen V-JEPA~2 usually chooses the same candidate for both horizons, and
fine-tuning corrects this only in part on SSv2. On Diving48, lower error tracks better temporal retrieval across DINO-Foresight
checkpoints. Over three seeds, temporal-margin and variance penalties raise error and
improve within-video retrieval for both predictors. On identical tokens, the lowest-error map ranks first for a linear
head and last for an attentive probe.

\section{Experimental setting}
\label{sec:rule}

\paragraph{Videos and forecasts.}
We evaluate V-JEPA~2 on Something-Something~v2 (SSv2) \citep{goyal2017something},
Kinetics-400 \citep{kay2017kinetics} and Diving48 \citep{li2018resound}. For a video
with at least 32 frames, the first half is the \emph{prefix}. The third and fourth
quarters are the \emph{near} and \emph{far} segments. We sample eight frames uniformly
from each of these three intervals. This gives the prefix half the sampling rate of
either future segment. The predictor receives only the encoded prefix and the target
positions. Our default encoder is ViT-L, with 256 tokens of dimension $d=1{,}024$ for every
two frames. We specify how we encode the observed targets for each retrieval test.
For DINO-Foresight, the prefix is four frames and each forecast step advances one frame
on the sampling grid (\S\ref{sec:horizons}).

\paragraph{Error and calibration.}
V-JEPA~2's training loss uses L1 distance to layer-normalized target tokens.
When evaluating tokens in the encoder space read by the classifiers, we use squared
distance. In each space we divide the total test error by the error of copying the prefix
tokens position by position, applying layer normalization to the copy for L1.
The main V-JEPA~2 forecasting split has 3{,}550 SSv2, 3{,}994 Kinetics-400 and
3{,}016 Diving48 test videos, with a disjoint calibration split of the same size to within
one video. We estimate constants, rescaling statistics and regression maps on calibration
videos without action labels. Where reported, 95\% intervals use 2{,}000 bootstrap draws
over test videos, paired for differences. Differences are computed before rounding.

\paragraph{Cross-video and within-video retrieval.}
Cross-video retrieval ranks the true future against other videos at the same horizon.
Within-video retrieval asks which of a video's two segments was requested.
A forecast can therefore identify the clip but not the temporal stage, or the reverse.
Bootstrapping by video keeps both requests together. We score V-JEPA~2 at each horizon before averaging over near and far.
Each of DINO-Foresight's six steps ranks its video's six future frames (chance 16.7\%).

\paragraph{Two uses of an action classifier.}
For forecasting, we train a separate classifier on each input condition, including the
prefix alone, the prefix and its forecast, and the prefix and the observed future. This
gives each representation its own fitted reader. For view repair, we instead freeze a
classifier fitted on full clips and fit the correction on pairs of full and reduced views.
The change of protocol lets us
give two existing readers exactly the same token estimates and compare how they rank them.

\section{Evaluating latent video forecasts}
\label{sec:distance}

\subsection{Focusing only on prediction error can miss large differences in retrieval}
\label{sec:future}

\begin{figure}[!htb]
\centering
\includegraphics[width=.86\linewidth]{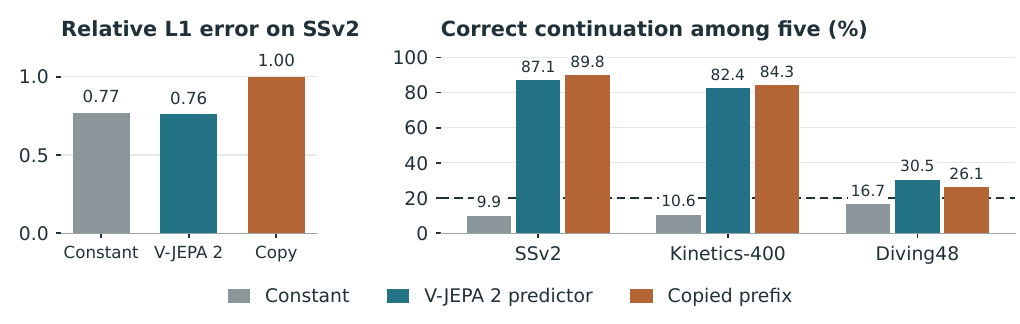}
\caption{Error and cross-video retrieval under V-JEPA~2's training criterion.
Left, SSv2 L1 error relative to the copied prefix. Right, the fraction of requests for which
the observed future is closest among five candidates, averaged over the two horizons.
The four distractors are the test videos whose mean prefix tokens have the highest cosine similarity to the query's. The dashed line gives the 20\% chance reference for five random candidates.}
\label{fig:future}
\end{figure}

On SSv2, we compare a constant prediction shared by all videos, the V-JEPA~2 forecast and
a copy of the prefix. We encode the prefix and both observed futures together to obtain
the target tokens. The constant is the mean of the layer-normalized future tokens on the
calibration split. Its relative L1 error is 0.77, close to the predictor's 0.76, with
the copied prefix at 1.00 by definition. Using the same distance, we rank the correct
continuation against four others whose prefixes resemble the query. \textbf{The constant
retrieves the correct video on 9.9\% of requests, the predictor on 87.1\%}, and the copied
prefix on 89.8\% (Fig.~\ref{fig:future}). Almost identical errors accompany very different
abilities to identify the video. The copy has the highest error of the three and the
highest retrieval accuracy on this dataset.

A weak correlation between prefix and future explains the constant's error. If the two
have equal means and variances and correlation $\rho$, copying the prefix costs
$\mathbb{E}\|Y-X\|^2=2(1-\rho)\,\mathbb{E}\|Y-\mu\|^2$. The constant's squared error
relative to the copy is then $1/(2(1-\rho))$, and its L1 ratio is the square root of
that under Gaussian residuals. The measured correlations ($\rho = 0.16$ on SSv2 and Kinetics-400; $\rho = 0.03$ on Diving48) predict the constant's relative L1 error on layer-normalized tokens to within 0.002 for the first two and to within 0.015 on Diving48 (Appendix~\ref{app:crossvideo}, Table~\ref{tab:rho}).

\paragraph{What the candidate set controls.}
A constant contains no information about which video supplied the prefix, yet its
retrieval accuracy depends on how the distractors are sampled: 20.5\% with five random
candidates on SSv2 in encoder space, and lower with prefix-matched distractors. Searching all test
futures removes the sampling of distractors altogether. In the predictor's training space, the predictor then retrieves 65.0\% and the copied prefix 80.1\% on SSv2
(Appendix~\ref{app:crossvideo}, Table~\ref{tab:nativeall}).

The ordering also depends on the dataset. Among five prefix-matched candidates,
the predictor trails the copied prefix by 2.7 points on SSv2 and by 1.9 on Kinetics-400.
On Diving48 it leads by 4.4 points \ci{+3.0}{+5.8}. The Diving48 constant has a lower relative L1 error than the
predictor (0.70 versus 0.74), yet it identifies the correct video less frequently.

\paragraph{Rescaling in encoder space.}
The released probe reads encoder tokens. Matching each predicted dimension's mean and
standard deviation to those of observed futures on unlabeled calibration videos raises
\textbf{SSv2 relative squared error from 0.69 to 0.85. Yet retrieval among all 3{,}550 futures
rises from 0.4\% to 86.2\%.} The raw predictor retrieves 65.0\% of these same futures
under its native L1 criterion, so the 0.4\% reflects a mismatch of scales
(Appendix~\ref{app:crossvideo}). Under squared distance, ranking candidates $Y'$ with mean $\bar\mu$ minimizes
$\|\tilde Y'\|^2-2\langle\hat Y-\bar\mu,\tilde Y'\rangle$ with $\tilde Y'=Y'-\bar\mu$, which favors
candidates near $\bar\mu$ whenever $\|\hat Y-\bar\mu\|$ is small relative to their spread.

On five fixed candidates, rescaling moves the predictor ahead of the copied prefix under
token distance and widens its existing lead under pooled cosine. The released probe still agrees more often with the copy than with the rescaled forecast (Table~\ref{tab:encoderreads}).

\begin{table}[!htb]
\centering\small
\setlength{\tabcolsep}{3.5pt}
\begin{tabular}{lrrrrr}
\toprule
 & Relative squared & \multicolumn{3}{c}{Correct video among five (\%)} & All 3{,}550 (\%) \\
\cmidrule(lr){3-5}\cmidrule(lr){6-6}
Forecast & error & Token distance & Pooled cosine & Probe agreement & Token distance \\
\midrule
Constant & 0.62 & 9.4 & 8.4 & 18.8 & 0.03 \\
V-JEPA~2 predictor & 0.69 & 33.3 & 91.7 & 21.0 & 0.4 \\
Layer norm reversed & 0.60 & 74.8 & 91.7 & 23.0 & 36.1 \\
Rescaled predictor & 0.85 & 92.3 & 94.6 & 36.1 & 86.2 \\
Copied prefix & 1.00 & 80.0 & 90.6 & 56.4 & 55.0 \\
\bottomrule
\end{tabular}

\caption{Cross-video retrieval in encoder space on SSv2. Each forecast ranks the same five candidates in the middle columns and all 3{,}550 test futures in the last. Probe agreement ranks by KL divergence
between the released SSv2 probe's class distributions. The full comparison is in Appendix~\ref{app:crossvideo}.}
\label{tab:encoderreads}
\end{table}

\paragraph{The anticipation protocol changes the comparison with the copy.}
We additionally adapt the V-JEPA~2 authors' action anticipation protocol \citep{assran2025vjepa2} to Kinetics-400, using 32 prefix frames at 8~fps and evaluating targets one and two seconds ahead.
The constant again nearly matches the predictor's relative L1 error (0.783 versus 0.775)
and retrieves at chance among all test futures. With that candidate set and L1 distance,
the predictor trails the copied prefix by 9.2 points on Kinetics-400 in the two-segment
protocol. In the anticipation protocol it leads by 4.8 points \ci{+3.9}{+5.8} (Appendix~\ref{app:horizonchecks}, Table~\ref{tab:anticip}).

The two-segment task samples the prefix at half the rate of the futures. We repeat it
with uniform spacing, either by sampling sixteen prefix frames from the first half or by
sampling eight from the second quarter alone. In the longer SSv2 context the five-way
difference between predictor and copy is only $+0.4$ points \ci{-0.3}{+1.0}. Searching
all futures still favors the copy, but its lead shrinks to 1.4 points. 
The constant nearly matches the predictor's error with the larger ViT-H and ViT-g encoders.
Across sampling protocols and encoder sizes, the constant's relative error is more stable than the retrieval ranking of the predictor and the copied prefix (Appendix~\ref{app:crossvideo} and~\ref{app:horizonchecks}, Table~\ref{tab:uniform}).

\subsection{Identifying the video can be easier than identifying the requested horizon}
\label{sec:horizons}

\begin{figure}[!htb]
\centering
\includegraphics[width=.96\linewidth]{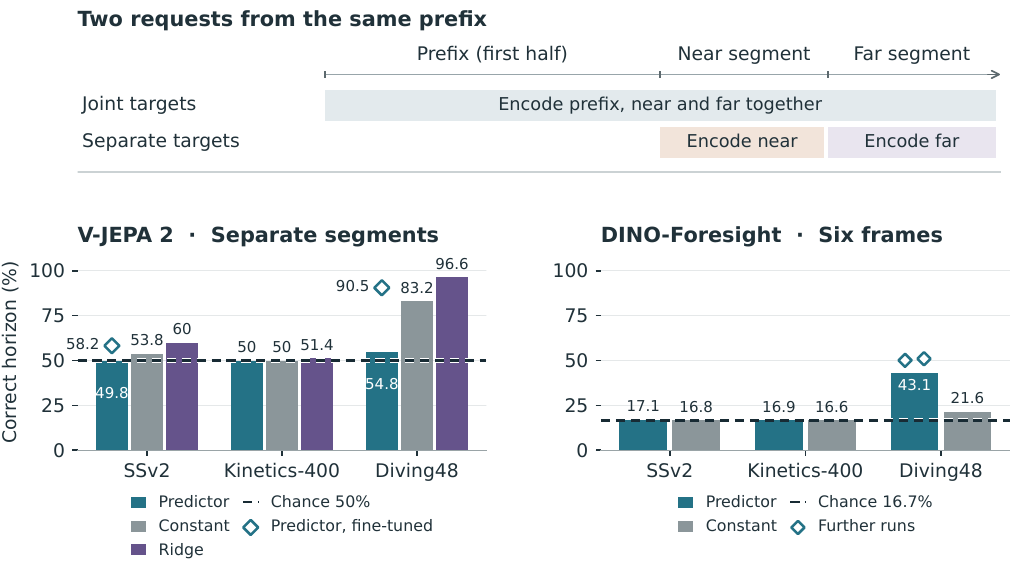}
\caption{Within-video horizon retrieval, averaged over requested horizons
(bars). The top schematic contrasts joint full-clip encoding with separate
encoding from a common temporal starting position. V-JEPA~2 (left) ranks
each video's two separately encoded future segments by cosine similarity of
their mean tokens (chance 50\%). DINO-Foresight (right) ranks six individually
encoded future frames by token distance (chance 16.7\%). V-JEPA~2 bars use the predictor frozen as released; diamonds mark it after fine-tuning under its native loss
(three-seed means, none on Kinetics-400; Table~\ref{tab:seeds}). The ridge and DINO-Foresight are fitted on each dataset's unlabeled training videos. On Diving48, the DINO-Foresight bar shows the first run and the markers show the next two
(50.1\% and 51.0\%).}
\label{fig:horizons}
\end{figure}

Objects and scenery can identify a video across segments. We therefore ask for a near
and a far forecast from the same prefix. Each forecast is scored against both segments
of its own video and is correct if it ranks the requested one first. A
\emph{horizon-specific constant} uses one calibration mean for all near requests and
another for all far requests (Fig.~\ref{fig:horizons}).

\paragraph{How the targets are encoded matters.}
In the joint encoding the near and far segments occupy different temporal positions. On
SSv2 the horizon-specific constant can exploit that cue without observing the prefix. \textbf{It
retrieves the requested segment on 74.3\% of requests under L1, compared with 59.9\%
for V-JEPA~2.} We then encode each future segment separately, starting it at the same
temporal position and excluding the rest of the clip. This changes the contextual
information in the target as well as its position. On these targets the predictor is
near chance and \textbf{selects the same segment for both requests in 92.2\% of videos} under L1
(Table~\ref{tab:within}). Cross-video identification survives separate encoding. The constant and V-JEPA~2 still
have the same relative L1 error on SSv2, and the cross-video rankings persist (Appendix~\ref{app:crossvideo}).

Separate encoding does not cause the repeated-segment choice. In V-JEPA~2's own anticipation setting on Kinetics-400, with jointly encoded tubelets, the predictor selects the same candidate in 93.2\% of
videos and retrieves the requested one on 52.4\% under L1, against 81.1\% for the
horizon-specific constant (on Diving48: same candidate in 87.4\% of videos, with 54.5\%
retrieval versus 87.4\% for the constant). On Kinetics-400, predictor, constant and ridge all fall near chance with separately encoded tubelets (Appendix~\ref{app:horizonchecks}, Tables~\ref{tab:horizon} and~\ref{tab:anticip}). On the 499 Diving48 videos long enough for the
same protocol, the constant still exceeds the predictor on separately encoded targets
by 11.8 points under L1 \ci{+9.4}{+14.2}.

\begin{table}[!htb]
\centering\small
\setlength{\tabcolsep}{4pt}
\begin{tabular}{lrrrrrrrr}
\toprule
 & \multicolumn{3}{c}{Targets of joint encoding} & \multicolumn{5}{c}{Each future encoded alone} \\
\cmidrule(lr){2-4}\cmidrule(lr){5-9}
Right horizon (\%), chance 50 & L1 & squared & cosine & L1 & squared & cosine & same & both right \\
\midrule
V-JEPA 2 predictor & 59.9 & 51.5 & 49.2 & 49.6 & 49.8 & 49.8 & 95.5 & 2.1 \\
V-JEPA 2 predictor, rescaled & -- & 70.3 & 69.5 & -- & 50.5 & 51.5 & 95.6 & 3.7 \\
Constant for each horizon & 74.3 & 56.3 & 84.4 & 51.5 & 51.2 & 53.8 & 90.3 & 8.7 \\
Ridge fit on unlabeled videos & -- & 63.6 & 91.6 & -- & 54.0 & 60.0 & 76.8 & 21.6 \\
\bottomrule
\end{tabular}

\caption{Two requests on all 3{,}550 SSv2 videos. For each target encoding we
report retrieval of the requested horizon under L1 in training space and under squared
distance or pooled cosine similarity in encoder space. For separately encoded targets,
we give the percentage of videos where the two cosine requests select
the same segment or where both are correct. Under L1 the predictor selects the same
segment in 92.2\% of videos. The predictor is frozen; ridge is fitted on unlabeled SSv2 videos.}
\label{tab:within}
\end{table}

\paragraph{Do the segments carry temporal information?}
On SSv2, a classifier given the prefix and both observed segments orders the segments
correctly on 89.2\% of test videos. A separate ridge for each horizon, trained on unlabeled
pairs and given only the prefix at prediction time, reaches 60.0\% retrieval by cosine
similarity. On Diving48, even the average near and far segments are distinct enough for
\textbf{the constant to reach 83.2\%. The predictor reaches 54.8\%} and the ridge 96.6\% under
the same cosine criterion. On Kinetics-400 all three are near chance
(Table~\ref{tab:horizon}).

\paragraph{Order visible in the observations and order recoverable from the prefix.}
A classifier given both observed SSv2 segments orders them correctly on 88.5\% of videos
without seeing the prefix. Among the 2{,}219 videos the order classifier gets right with
confidence above 90\%, frozen V-JEPA~2 retrieves the requested horizon on just 49.4\%
of requests by pooled cosine. The ridge, fitted directly to separately encoded targets, reaches 63.8\% (Appendix~\ref{app:horizonchecks}).

A forecast that always selects the same segment scores exactly $1/K$ across $K$ requests: 50\% for two segments and
16.7\% for six frames. Mean accuracy cannot separate it from random choice. With two horizons, it never gets both right. We therefore also report the fraction of
videos in which both forecasts succeed (Table~\ref{tab:within}). On separately encoded SSv2 targets,
V-JEPA~2 retrieves both segments on 2.1\% of videos by cosine similarity, compared with
21.6\% for the ridge. On Diving48 the ridge gets both requests right on 93.3\% of videos.
The horizon-specific constant already does so on 66.6\%.

\paragraph{Lower error tracks better temporal retrieval across DINO-Foresight checkpoints on Diving48.}
DINO-Foresight forecasts six successive frames at intervals of about 0.17 seconds. Its frozen
DINOv2 encoder processes each frame independently, including during training. Mean
within-video retrieval is close to the one-in-six chance level on SSv2 and Kinetics-400.
On Diving48 it reaches 43.1\% in the first run and 50.1\% in a second run with the same
settings. Across twelve checkpoints of the second run, lower mean error goes with better
mean retrieval (Spearman $\rho=-0.97$). A third run with another seed gives
$\rho=-0.95$ and ends at 51.0\%; a fourth diverged (Appendix~\ref{app:dino}, Table~\ref{tab:traj}). On SSv2, mean error falls by about
10\% over training while within-video retrieval stays at 16.7--17.1\%.
Averaging over steps hides a difference between short and long forecasts.
On SSv2, the predictor retrieves the first future frame on 91.8\% of requests and the
sixth on 0.9\%. Copying the last observed frame gives almost the same pattern.
On Diving48, the first run beats the step-specific constant at step three but trails it at step six, where runs two and three score close to it (Table~\ref{tab:dinofsteps}). The association across checkpoints holds for the mean over six steps; the final step is sensitive to the training run.

\begin{table}[!htb]
\centering\small
\begin{tabular}{lrrr}
\toprule
Diving48 & Step 3 & Step 6 & Mean over six steps \\
\midrule
Step-specific constant & 14.8 & 38.0 & 21.6 \\
Last frame held & 1.8 & 1.0 & 16.7 \\
DINO-Foresight, first run & 37.6 & 19.9 & 43.1 \\
DINO-Foresight, second run & 42.0 & 39.7 & 50.1 \\
DINO-Foresight, third run & 45.1 & 40.3 & 51.0 \\
\bottomrule
\end{tabular}

\caption{Within-video frame retrieval (\%) on the same 979 Diving48 test videos. Step
three is roughly half a second ahead and step six is one second ahead. Chance is
16.7\%.}
\label{tab:dinofsteps}
\end{table}

\textbf{Trading pointwise loss for temporal separation.}
Each model’s native loss rewards a forecast for being close to its target, but not for being closer to it than to other tokens of the same video. To test whether accepting larger pointwise error improves horizon separation, we add a penalty comparing each forecast $\hat y$ with a reference token $r$ it should not match. With $d$ the native per-token distance and $y$ the target, we set $\mathcal{L}_{\text{margin}}= \operatorname{mean}\bigl[\,d(\hat y,y)-d(\hat y,r)+\alpha\,\operatorname{sg}[d(y,r)]\,\bigr]_+$ with $\alpha = 0.25$, where $[z]_+ = \max\{0,z\}$, $\operatorname{sg}$ stops the gradient, and the mean runs over token positions and batch members. The forecast must be closer to its target than to the reference by a quarter of the distance between the two: the requirement grows with how much the scene has changed and vanishes for static tokens. 
For DINO-Foresight the reference is the token at the same location in the last context frame; for V-JEPA~2 it is, in turn, the prefix token and the target of the other horizon. A batch-level variance hinge \citep{bardes2022vicreg} keeps forecasts from collapsing to a constant, and both predictors train with $\mathcal{L}=\mathcal{L}_{\text{base}}+0.5\,\mathcal{L}_{\text{margin}}+0.1\,\mathcal{L}_{\text{var}}$ (Appendix~\ref{app:modified-loss}).

We train on SSv2 and Diving48 with frozen encoders and matching all optimization settings to a baseline trained under the native loss alone.
Because mean within-video retrieval on Kinetics-400 remained within 1.4 percentage points of chance across all tested methods with separately encoded targets (Appendix ~\ref{app:horizonchecks}, Table~\ref{tab:horizon}), we exclude it from this predictor training.
To separate task adaptation from the loss on V-JEPA~2, we first fine-tune its ViT-L predictor for 12{,}000 steps on disjoint unlabeled clips under native L1 alone. 
Native fine-tuning lifts separately encoded horizon retrieval from 51.9\% to 96.3\% on Diving48 and from 49.9\% to 64.1\% on SSv2, showing that masked-pretraining mismatch explains part of the repeated-segment choice. 
However, after L1 adaptation, the predictor still selects the same segment for both requests on 18.9\% of Diving48 and 78.6\% of SSv2 videos by pooled cosine similarity.

\begin{table}[t]
\centering\small
\begin{tabular}{llrr}
\toprule
Dataset & Raw forecast measurement & DINO-Foresight $\Delta$ [95\% CI] & V-JEPA~2 $\Delta$ [95\% CI] \\
\midrule
Diving48 & Relative training-space error & $+0.048$ [$+0.042, +0.054$] & $+0.027$ [$+0.027, +0.027$] \\
         & Within-video retrieval (pp)   & $+5.1$ [$+1.4, +8.8$]       & $+1.5$ [$+1.4, +1.6$] \\
         & All-test retrieval (pp)       & $-0.9$ [$-2.7, +1.0$]       & $+0.0$ [$-1.1, +1.2$] \\
\midrule
SSv2     & Relative training-space error & $+0.054$ [$+0.026, +0.083$] & $+0.037$ [$+0.036, +0.038$] \\
         & Within-video retrieval (pp)   & $+3.9$ [$+3.4, +4.4$]       & $+1.8$ [$+0.7, +2.9$] \\
         & All-test retrieval (pp)       & $-1.1$ [$-1.9, -0.2$]       & $+2.2$ [$+1.7, +2.7$] \\
\bottomrule
\end{tabular}
\caption{Modified minus native loss (three-seed means, 95\% $t$ intervals). DINO-Foresight averages six steps under SmoothL1
(chance 16.7\%), V-JEPA~2 two horizons under L1 (chance 50\%).
We encode targets separately for within-video retrieval, jointly otherwise (per-seed values: Appendix~\ref{app:modified-loss}).}
\label{tab:modified-loss}
\end{table}

Across all four pairs, the modified loss raises relative training-space error ($+0.027$ to $+0.054$) while improving within-video horizon retrieval (Table~\ref{tab:modified-loss}).
On Diving48, step six accounts for most of DINO-Foresight's 5.1-point mean gain: there retrieval rises from 35.9\% to 53.3\% over three seeds ($+17.4$ points \ci{+7.4}{+27.5}). The step-specific constant gives 37.5\% (Appendix~\ref{app:modified-loss}).
On SSv2, mean within-video retrieval reaches 20.8\%, 3.9 points above the native-loss predictor \ci{+3.4}{+4.4}.
For V-JEPA~2, \textbf{the modified objective raises SSv2 relative L1 error to 0.778 on average, above the constant (0.772) in every seed}, and above both the native and frozen predictors.
\textbf{Yet it achieves the highest accuracy of the three predictors} on both separately encoded horizon retrieval (65.9\% under L1; both requests right on 23.1\% of videos by cosine similarity versus 18.9\% native and 1.9\% frozen) and all-test cross-video retrieval (85.7\%).
On Diving48, it halves repeated-segment choices by cosine (18.9\% to 10.1\%) and gets both horizons right on 89.8\% of videos ($+8.7$ points \ci{+7.0}{+10.5}).

\subsection{The lowest-error correction can rank first for one reader and last for another}
\label{sec:tokens}

\paragraph{Does adding a forecast help recognize the action?}
A forecast is a function of the prefix, so it can help only by making the prefix's
information easier for a classifier to use. On SSv2 we refit the released V-JEPA~2 attentive probe separately
for each input. Prefix-only accuracy is
56.1\%. \textbf{Appending the two predicted futures gives 55.7--56.1\%, while appending
the observed futures gives 72.3\%}, a gain of 16.2 points \ci{+15.0}{+17.6}. With more labels, appending just the near continuation
gives the same pattern across encoder sizes and probe initializations, so added temporal positions do not explain the result. DINO-Foresight also shows no consistent gain from appending predictions to its prefix.
For V-JEPA~2, swapping the appended continuation for another video's costs 49.6 points for an observed future and 0.2 for a raw prediction. A probe refit on the prediction alone reaches 24.9\% against 62.4\% on the observed future. For further details, see Appendix~\ref{app:action}.

\paragraph{Frozen readers on prefix forecasts.}
Passing the eight-frame prefix plus one of seven candidate near forecasts to two frozen SSv2 readers, the released attentive probe and a linear head on the mean token (Appendix~\ref{app:action}, Table~\ref{tab:freaders}), hints at a reader divergence: the lowest-error token ridge ranks first for the linear head (and leads rescaled V-JEPA~2 by 4.9 points \ci{+3.8}{+6.0} when read alone) while costing the attentive probe 0.7 points \ci{-1.3}{-0.1} versus copying the prefix.
Fine-tuning V-JEPA~2 on SSv2 unlabeled clips raises continuation-only probe accuracy from 24.6\% to 34.3\% (with the modified loss adding $+2.5$ points over native L1 for the frozen attentive probe and $+3.7$ for the linear head on near forecasts), yet appending either fine-tuned forecast still leaves refitted attentive probes at 56.1--56.3\% (Appendix~\ref{app:modified-loss}).
Since the prefix dominates, in the next step we use fewer real frames.

\paragraph{Two frozen readers of the same tokens.}
To isolate the reader's contribution, we estimate full-clip tokens from a view with fewer
frames. We call this task \emph{view repair}. The correction maps are fitted on unlabeled
pairs of reduced and full views. Only the reduced view is available at test time.
The full clip has 16 frames on SSv2 and 32 on Diving48. For a two-frame input, we repeat
its 256 tokens along the time axis to match the full clip's token count. One frozen reader, the released attentive probe, reads all the tokens.
The other is a linear head trained to classify full clips from the mean token; on corrected
tokens it reads their mean over positions.

A clip has $N$ tokens of dimension $d$. For position $n$, let $w_n$ denote the reduced-view
token, $f_n$ the full-view target, and $s_n$ the mean of $f_n-w_n$ over calibration videos.
A position shift alone gives $b_n=w_n+s_n$. With $x_n$ the standardized reduced-view token
and $\bar x$ its mean over the positions of the video, the \emph{token ridge} is
\begin{equation}
    \hat f_n=b_n+W[x_n;\bar x],\qquad W\in\mathbb{R}^{d\times 2d}.
    \label{eq:main-token-map}
\end{equation}
We fit $W$, shared across positions and without a rank constraint, to the residual $f_n-b_n$ by
regularized least squares and choose the penalty on held-out calibration videos. A low-rank alternative restricts the correction to 64
directions of the attentive probe's gradients on full clips (Appendix~\ref{app:maps}). Keeping that
subspace, the inputs and the calibration pairs fixed, we change only the fitting objective. One
objective minimizes squared token error in the subspace. The other is
\begin{equation}
    \min_A\ \sum_i \mathrm{KL}\!\left(h(f^i)\,\middle\|\,h(\hat f^i(A))\right),
    \label{eq:main-reader-fit}
\end{equation}
where $A$ holds the map's coefficients, $h$ returns the frozen attentive probe's distribution over
classes and $i$ indexes calibration videos. Neither objective uses action labels. We minimize
Eq.~\eqref{eq:main-reader-fit} by gradient descent; a closed-form variant (``steps'' in Fig.~\ref{fig:reader-order}) is in Appendix~\ref{app:closed}.

On SSv2, we calibrate the maps on 2{,}000 training videos without using their labels. We separately train the linear head on 7{,}830 labeled clips from the same pool of 8{,}700 training videos and evaluate both frozen readers on 24{,}777 validation videos.
The token ridge achieves the lowest squared error on held-out calibration clips. On the same corrected tokens, \textbf{the attentive probe falls from 38.0\% to 5.0\%, while the linear head rises from 14.0\% to 16.8\%} (Fig.~\ref{fig:reader-order}). The ranking also reverses on Diving48
with eight real frames. Relative to the uncorrected input, the token ridge costs the
attentive probe 28.8 points and gains the linear head 7.0 (Appendix~\ref{app:fullreaders}, Table~\ref{tab:criteria8}).

\begin{figure}[!htb]
\centering
\includegraphics[width=.95\linewidth]{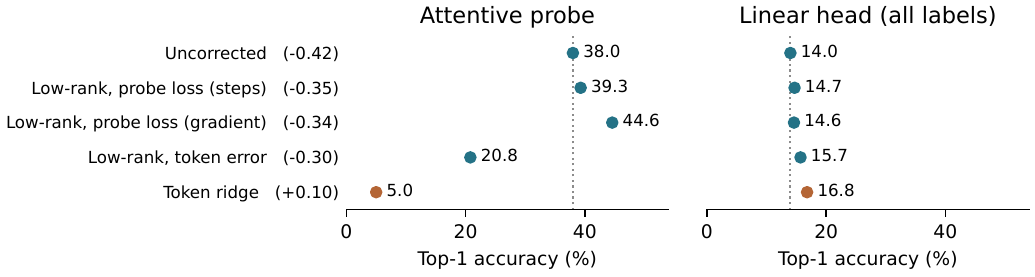}
\caption{Two frozen readers of the same SSv2 tokens estimated from two frames. Rows are
ordered by increasing token fit ($R^2$ on held-out calibration clips).
Dotted lines: uncorrected tokens. The lowest-error map, the token ridge,
ranks last for the attentive probe and first for the linear head.}
\label{fig:reader-order}
\end{figure}

The relative strength of the two readers matters when interpreting these changes. The
released attentive probe reaches 72.2\% when it receives the full SSv2 clip. The linear
head trained on 7{,}830 labeled clips reaches 33.7\% on held-out full training clips.
Those reference accuracies come from different evaluation sets. The comparison in
Fig.~\ref{fig:reader-order} instead evaluates the change for each reader on the same test
videos. Training the linear head on just 1{,}800 full clips gives the same ordering at
the extremes. The token ridge is again its best map, 2.0 points above the uncorrected view \ci{+1.6}{+2.3}, while the map fitted by gradient descent to the attentive
probe's loss gives this head no gain.

\paragraph{Holding the map fixed and changing its fitting objective.}
We fit the same rank-64 map on the same pairs either to minimize squared token error
within its output subspace or to match the attentive probe's full-view output distribution.
Fitting to the probe improves its top-1 accuracy on both datasets, even though token fit
deteriorates (Table~\ref{tab:rankcompare}). 

\begin{table}[!htb]
\centering\small
\begin{tabular}{lrrrr}
\toprule
 & \multicolumn{2}{c}{SSv2} & \multicolumn{2}{c}{Diving48} \\
\cmidrule(lr){2-3}\cmidrule(lr){4-5}
Rank-64 fitting objective & Token $R^2$ & Top-1 (\%) & Token $R^2$ & Top-1 (\%) \\
\midrule
Squared token error & $-0.30$ & 20.8 & $-0.63$ & 9.5 \\
Probe loss, three closed-form steps & $-0.35$ & 39.3 & $-0.71$ & 13.9 \\
Probe loss, gradient descent & $-0.34$ & 44.6 & $-0.70$ & 20.9 \\
\bottomrule
\end{tabular}

\caption{Fitting objective at fixed rank. Each map estimates full-clip tokens from two
real frames. Higher $R^2$ means smaller squared error on held-out calibration clips.
Top-1 is the frozen attentive probe's accuracy over all action classes.
Table~\ref{tab:criteria} in Appendix~\ref{app:fullreaders} also gives the full-view and uncorrected baselines.}
\label{tab:rankcompare}
\end{table}

\paragraph{How far does the reader comparison generalize?}
Squared-error regression targets the conditional mean $\mu(X)=\mathbb{E}[Y\mid X]$ of the full
tokens, and a linear ridge gives its best linear approximation. A linear head commutes with
expectation, so an estimate of the mean tokens also estimates the mean logits. Because
$\operatorname{Cov}(Y)=\operatorname{Cov}(\mu(X))+\mathbb{E}[\operatorname{Cov}(Y\mid X)]$, remaining
uncertainty reduces the variance of $\mu(X)$ relative to the full tokens, and a nonlinear attentive
probe trained on full views can respond to that shift.
Matching the token ridge output's per-dimension means and standard deviations to the
full tokens raises SSv2 attentive-probe accuracy from 5.0\% to 16.8\%, recovering about a
third of the loss from the uncorrected view, even as token fit deteriorates. The gain
for the linear head also depends on how much of the clip is visible. At twelve and
fourteen SSv2 frames its advantage over the uncorrected view is within sampling
uncertainty (Appendix~\ref{app:fullreaders}, Table~\ref{tab:frames}).
\paragraph{Thirteen dataset and view combinations.}
We also compare the readers on five-option action recognition. Classes are grouped by the
similarity of their names, and the reader chooses the highest-scoring of the five classes
in the group. We test one, two, four and eight distinct frames on SSv2, Diving48 and
UCF101, and add an SSv2 condition in which two frames are reduced to 32 pixels. Each
setting has its own disjoint calibration and test videos. Within a setting, both readers
see the same nine corrections, including the token ridge (Appendix~\ref{app:recsettings}, Table~\ref{tab:ladder}). With
nine corrections per setting each $\rho$ is noisy; we therefore read the pattern
across settings rather than any single value.

For the linear head, the Spearman correlation between token fit and accuracy is \textbf{positive
in all thirteen settings} (mean $+0.73$). For the attentive probe it is near zero in the four UCF101 settings
($-0.18$ to $+0.08$) and negative in all nine SSv2 and Diving48 settings, with a mean of
$-0.30$ across all thirteen (Appendix~\ref{app:recsettings}, Table~\ref{tab:readers}).
V-JEPA~2's own predictor shows the same pattern on seven of these settings (Appendix~\ref{app:recsettings}, Table~\ref{tab:ladder}):
filling in the missing frames raises $R^2$ in every one (from $[-1.21,-0.42]$ to $[-0.48,-0.22]$),
\textbf{yet attentive-probe accuracy falls in all seven, from 77.1\% to 70.8\% on average}.

\section{Related work}
\label{sec:related}

\citet{maheshwari2026persistence} retrieves temporal windows from the same video under the
training loss and finds little advantage for V-JEPA~2 over copying the encoded context.
We instead request two horizons from the same prefix, with a constant for each horizon and
separately encoded targets as controls.
DINO-Foresight and related work compare feature forecasts with a copy of the last frame
using frozen task heads \citep{karypidis2025dinoforesight,baldassarre2025back}.
Discrepancies between prediction error and downstream performance have been documented in
model-based control \citep{lambert2020objective} and JEPA planning
\citep{cheung2026onestep,min2026lowerror}. Squared error can favor averaging in pixel-space
prediction \citep{mathieu2016beyond,blau2018perception}, and rescaling can change
nearest-neighbor retrieval \citep{radovanovic2010hubs,conneau2018word}. For spatially
masked images, \citet{nguyen2026predictor} show that a refitted probe can read completed
features even when their squared error is high.
V-JEPA~2-AC \citep{assran2025vjepa2} and DINO-WM \citep{zhou2025dinowm} condition latent
prediction on actions and are evaluated by planning, and V-JEPA~2.1 adds a dense loss on
visible tokens \citep{murlabadia2026vjepa21}. Without an action or a latent variable, a
deterministic L1 or L2 predictor of a multimodal future approximates its conditional
median or mean \citep{lecun2022path}. With equal means and variances, the copy's skill score over a constant is
$2\rho-1$ \citep{murphy1988skill}; \citet{surazhsky2026persistence} measure world models against the persistence
floor, while we show that matching a constant's error says little about retrieval.
Our reader comparison builds on feature estimation from paired observations
\citep{deng2000splice,airen2026beyond} and on fitting maps through a downstream network
\citep{csiszarik2021similarity,balogh2025stitch}; the mean-shift baseline adapts
\citet{balestriero2026cwm}. Appendix~\ref{app:related} expands on related work.

\section{Limitations}
\label{sec:limits}

\paragraph{Forecasts and targets.}
We evaluate action-free video forecasts. V-JEPA~2 was pretrained to fill masked blocks.
Our two-segment task differs from its authors' anticipation protocol, for which SSv2 clips
are too short. Encoding each future by itself also changes the target the predictor was
trained to match. Fine-tuning V-JEPA~2's predictor on two-segment targets removes much of this mismatch on within-video retrieval but not the contrast between pointwise error and temporal separation (Section~\ref{sec:horizons}).
The comparison with the copied prefix depends on the protocol (Appendix~\ref{app:horizonchecks}, Table~\ref{tab:anticip}). 
Finally, DINO-Foresight checkpoint correlations rest on Diving48 runs, as SSv2 within-video retrieval stays near chance throughout native training. Planning and control remain open.

\paragraph{Readers and range of errors.}
We refit forecasting probes only on SSv2. The reversal between readers is large for tokens
estimated from two frames and small for prefix forecasts (Appendix~\ref{app:action}, Table~\ref{tab:freaders}). The linear head is a weaker full-view classifier
than the attentive probe. On SSv2 the token ridge explains 10--22\% of full-token variance
across inputs with two to fourteen real frames (Appendix~\ref{app:fullreaders}, Table~\ref{tab:frames}). The ordering of
readers and maps at higher levels of fit remains open.

\section{Conclusion}
\label{sec:conclusion}

On SSv2 the constant and V-JEPA~2 have almost the same training loss, yet their
forecasts differ sharply in how often they identify the video. Distinguishing two stages of a video ranks them differently again. For DINO-Foresight on Diving48, lower
error tracks better mean temporal retrieval over training, while temporal-margin and
variance penalties raise error and improve within-video retrieval for both
models. On SSv2, V-JEPA~2 trained with them has higher error than the constant, yet the highest retrieval accuracy of its three versions. Comparing checkpoints within a run and comparing forecasts with a constant answer
different questions about the loss. On identical tokens, the lowest-error map ranks first for a linear head and
last for an attentive probe. Instead, a map fitted to the probe's loss gains accuracy as token fit worsens. We recommend:

\begin{enumerate}[leftmargin=*,itemsep=2pt]
\item Report the target space and distance, with error and retrieval for a constant and a copied prefix.
\item Request multiple horizons from the same prefix. Test whether each forecast selects
its own future segment and compare it with a horizon-specific constant.
\item Evaluate the predictions with the reader that will use them. A correction that
improves one frozen classifier can reduce the accuracy of another on the same tokens.
\end{enumerate}

\label{end:main}
\clearpage
\bibliographystyle{plainnat}
\bibliography{refs}

@misc{balestriero2026cwm,
  author = {Balestriero, Randall and LeCun, Yann and Varaku, Kerda},
  title  = {Counterfactual World Models: {JEPAs} That Reason About ``What If''},
  year   = {2026}, howpublished = {arXiv:2611.24778},
  eprint = {2611.24778}, archivePrefix = {arXiv}
}

@misc{assran2025vjepa2,
  author = {Assran, Mido and Bardes, Adrien and Fan, David and Garrido, Quentin and Howes, Russell and Komeili, Mojtaba and Muckley, Matthew and Rizvi, Ammar and Roberts, Claire and Sinha, Koustuv and Zholus, Artem and Arnaud, Sergio and Gejji, Abha and Martin, Ada and Hogan, Francois Robert and Dugas, Daniel and Bojanowski, Piotr and Khalidov, Vasil and Labatut, Patrick and Massa, Francisco and Szafraniec, Marc and Krishnakumar, Kapil and Li, Yong and Ma, Xiaodong and Chandar, Sarath and Meier, Franziska and LeCun, Yann and Rabbat, Michael and Ballas, Nicolas},
  title  = {{V-JEPA} 2: Self-Supervised Video Models Enable Understanding, Prediction and Planning},
  year   = {2025}, howpublished = {arXiv:2506.09985},
  eprint = {2506.09985}, archivePrefix = {arXiv}
}

@inproceedings{deng2000splice,
  author = {Deng, Li and Acero, Alex and Plumpe, Mike and Huang, Xuedong},
  title  = {Large-Vocabulary Speech Recognition under Adverse Acoustic Environments},
  booktitle = {Proc. International Conference on Spoken Language Processing (ICSLP)}, year = {2000}, volume = {3}, pages = {806--809}
}

@misc{airen2026beyond,
  author = {Airen, Atharva and Pal, Anirban},
  title  = {Beyond Marginals: What Test-Time Feature Alignment Can and Cannot Recover},
  year   = {2026}, howpublished = {NewInML affinity event at NeurIPS 2026, poster},
  url    = {https://openreview.net/forum?id=cPD3wLGhFz}
}

@inproceedings{lenc2015understanding,
  author = {Lenc, Karel and Vedaldi, Andrea},
  title  = {Understanding Image Representations by Measuring Their Equivariance and Equivalence},
  booktitle = {CVPR}, year = {2015}, pages = {991--999}, eprint = {1411.5908}, archivePrefix = {arXiv}
}

@misc{garrido2024iwm,
  author = {Garrido, Quentin and Assran, Mahmoud and Ballas, Nicolas and Bardes, Adrien and Najman, Laurent and LeCun, Yann},
  title  = {Learning and Leveraging World Models in Visual Representation Learning},
  year   = {2024}, howpublished = {arXiv:2403.00504},
  eprint = {2403.00504}, archivePrefix = {arXiv}
}

@inproceedings{garrido2023sie,
  author = {Garrido, Quentin and Najman, Laurent and LeCun, Yann},
  title  = {Self-supervised learning of Split Invariant Equivariant representations},
  booktitle = {ICML}, series = {Proceedings of Machine Learning Research}, volume = {202}, year = {2023}, pages = {10975--10996}, eprint = {2302.10283}, archivePrefix = {arXiv}
}

@inproceedings{wang2020ddp,
  author = {Wang, Yang and Cao, Yang and Zha, Zheng-Jun and Zhang, Jing and Xiong, Zhiwei},
  title  = {Deep Degradation Prior for Low-Quality Image Classification},
  booktitle = {CVPR}, year = {2020}, pages = {11046--11055}
}

@inproceedings{tiwari2026frm,
  author = {Tiwari, Aditi and Stoica, Sofia and Khosla, Savya and Forsyth, David and Ji, Heng},
  title  = {Feature Recovery for Object Understanding After Irreversible Fire Damage},
  booktitle = {NeurIPS},
  year   = {2026}, eprint = {2609.12078}, archivePrefix = {arXiv}
}

@inproceedings{kong2017deepscn,
  author = {Kong, Yu and Tao, Zhiqiang and Fu, Yun},
  title  = {Deep Sequential Context Networks for Action Prediction},
  booktitle = {CVPR}, year = {2017}, pages = {3662--3670}
}

@misc{nguyen2026predictor,
  author = {Nguyen, William and Nguyen, Christopher},
  title  = {The {JEPA} Predictor: A Transferable Operator for Occluded Feature Completion},
  year   = {2026}, howpublished = {arXiv:2607.16274},
  eprint = {2607.16274}, archivePrefix = {arXiv}
}

@inproceedings{khan2026purifier,
  author = {Khan, Akib Mohammed and Krawczyk, Bartosz},
  title  = {Adversarially Robust Few-Shot Anomaly Detection with Vision Foundation Models},
  booktitle = {BMVC}, year = {2026}, eprint = {2510.13643}, archivePrefix = {arXiv}
}

@inproceedings{zhang2023ffn,
  author = {Zhang, Yitian and Bai, Yue and Liu, Chang and Wang, Huan and Li, Sheng and Fu, Yun},
  title  = {Frame Flexible Network},
  booktitle = {CVPR}, year = {2023}, pages = {10504--10513}, eprint = {2303.14817}, archivePrefix = {arXiv}
}

@inproceedings{alrasheed2026robust,
  author = {Alrasheed, Ali J. and Parast, Aryan Yazdan and Azam, Basim and Bailey, James and Akhtar, Naveed},
  title  = {Latent Video Prediction for World Modeling: An Evaluation Uncovering Intriguing Favorable Evidence},
  booktitle = {NeurIPS (Evaluation and Dataset Track)}, year = {2026}, note = {arXiv:2605.15618v2}, eprint = {2605.15618v2}, archivePrefix = {arXiv}
}

@inproceedings{csiszarik2021similarity,
  author = {Csisz{\'a}rik, Adri{\'a}n and K{\H o}r{\"o}si-Szab{\'o}, P{\'e}ter and Matszangosz, {\'A}kos K. and Papp, Gergely and Varga, D{\'a}niel},
  title  = {Similarity and Matching of Neural Network Representations},
  booktitle = {NeurIPS}, year = {2021}, volume = {34}, pages = {5656--5668}, eprint = {2110.14633}, archivePrefix = {arXiv}
}

@inproceedings{lambert2020objective,
  author = {Lambert, Nathan and Amos, Brandon and Yadan, Omry and Calandra, Roberto},
  title  = {Objective Mismatch in Model-based Reinforcement Learning},
  booktitle = {Learning for Dynamics and Control (L4DC)}, year = {2020}, volume = {120}, series = {Proceedings of Machine Learning Research}, pages = {761--770}
}

@misc{cheung2026onestep,
  author = {Cheung, Joshua and He, Zhang},
  title  = {One-Step Prediction Fidelity Is a Poor Proxy for Planning Performance in {JEPA} World Models},
  year   = {2026}, howpublished = {NeurIPS 2026 Workshop on World Models in Physical AI (WM-PAI)},
  note = {arXiv:2610.19375}, eprint = {2610.19375}, archivePrefix = {arXiv}
}

@misc{min2026lowerror,
  author = {Min, Rui and Li, Xianyao and Xu, Fang and Du, Jing},
  title  = {When Low Prediction Error Misleads Planning: Diagnosing Representation, Dynamics, and Decision Failures in Latent World Models},
  year   = {2026}, howpublished = {arXiv:2610.05550},
  eprint = {2610.05550}, archivePrefix = {arXiv}
}

@misc{maheshwari2026persistence,
  author = {Maheshwari, Animesh},
  title  = {Prediction or Persistence? {What} Future-Prediction Scores Miss About World Models},
  year   = {2026}, howpublished = {CoRL 2026 Workshop ``Do Robots Need World Models?''},
  note = {arXiv:2611.15082}, eprint = {2611.15082}, archivePrefix = {arXiv}
}

@misc{baldassarre2025back,
  author = {Baldassarre, Federico and Szafraniec, Marc and Terver, Basile and Khalidov, Vasil and Massa, Francisco and LeCun, Yann and Labatut, Patrick and Seitzer, Maximilian and Bojanowski, Piotr},
  title  = {Back to the Features: {DINO} as a Foundation for Video World Models},
  year   = {2025}, howpublished = {arXiv:2507.19468},
  eprint = {2507.19468}, archivePrefix = {arXiv}
}

@inproceedings{karypidis2025dinoforesight,
  author = {Karypidis, Efstathios and Kakogeorgiou, Ioannis and Gidaris, Spyridon and Komodakis, Nikos},
  title  = {{DINO-Foresight}: Looking into the Future with {DINO}},
  booktitle = {NeurIPS}, year = {2025}, volume = {38}, pages = {181689--181721}
}

@inproceedings{blau2018perception,
  author = {Blau, Yochai and Michaeli, Tomer},
  title  = {The Perception-Distortion Tradeoff},
  booktitle = {CVPR}, year = {2018}, pages = {6228--6237}
}

@inproceedings{mathieu2016beyond,
  author = {Mathieu, Michael and Couprie, Camille and LeCun, Yann},
  title  = {Deep Multi-Scale Video Prediction Beyond Mean Square Error},
  booktitle = {ICLR}, year = {2016}
}

@inproceedings{balogh2025stitch,
  author = {Balogh, Andr{\'a}s and Jelasity, M{\'a}rk},
  title  = {How Not to Stitch Representations to Measure Similarity: Task Loss Matching versus Direct Matching},
  booktitle = {AAAI}, year = {2025}, volume = {39}, pages = {15472--15480}
}

@article{radovanovic2010hubs,
  title={Hubs in space: Popular nearest neighbors in high-dimensional data},
  author={Radovanovi{\'c}, Milo{\v{s}} and Nanopoulos, Alexandros and Ivanovi{\'c}, Mirjana},
  journal={Journal of Machine Learning Research},
  volume={11},
  pages={2487--2531},
  year={2010}
}

@inproceedings{conneau2018word,
  title={Word translation without parallel data},
  author={Conneau, Alexis and Lample, Guillaume and Ranzato, Marc'Aurelio and Denoyer, Ludovic and J{\'e}gou, Herv{\'e}},
  booktitle={ICLR},
  year={2018}
}

@inproceedings{goyal2017something,
  author = {Goyal, Raghav and Ebrahimi Kahou, Samira and Michalski, Vincent and Materzynska, Joanna and Westphal, Susanne and Kim, Heuna and Haenel, Valentin and Fruend, Ingo and Yianilos, Peter and Mueller-Freitag, Moritz and Hoppe, Florian and Thurau, Christian and Bax, Ingo and Memisevic, Roland},
  title = {The {``Something Something''} Video Database for Learning and Evaluating Visual Common Sense},
  booktitle = {ICCV},
  year = {2017},
  pages = {5842--5850}
}

@misc{kay2017kinetics,
  author = {Kay, Will and Carreira, Joao and Simonyan, Karen and Zhang, Brian and Hillier, Chloe and Vijayanarasimhan, Sudheendra and Viola, Fabio and Green, Tim and Back, Trevor and Natsev, Paul and Suleyman, Mustafa and Zisserman, Andrew},
  title = {The {Kinetics} Human Action Video Dataset},
  year = {2017},
  howpublished = {arXiv:1705.06950},
  eprint = {1705.06950},
  archivePrefix = {arXiv}
}

@inproceedings{li2018resound,
  author = {Li, Yingwei and Li, Yi and Vasconcelos, Nuno},
  title = {{RESOUND}: Towards Action Recognition without Representation Bias},
  booktitle = {ECCV},
  year = {2018},
  doi = {10.1007/978-3-030-01231-1_32}
}

@techreport{soomro2012ucf101,
  author = {Soomro, Khurram and Zamir, Amir Roshan and Shah, Mubarak},
  title = {{UCF101}: A Dataset of 101 Human Action Classes from Videos in the Wild},
  institution = {Center for Research in Computer Vision, University of Central Florida},
  number = {CRCV-TR-12-01},
  year = {2012}
}

@misc{lecun2022path,
  author = {LeCun, Yann},
  title = {A Path Towards Autonomous Machine Intelligence},
  year = {2022},
  howpublished = {OpenReview, version 0.9.2},
  url = {https://openreview.net/pdf?id=BZ5a1r-kVsf}
}

@inproceedings{zhou2025dinowm,
  author = {Zhou, Gaoyue and Pan, Hengkai and LeCun, Yann and Pinto, Lerrel},
  title  = {{DINO-WM}: World Models on Pre-trained Visual Features enable Zero-shot Planning},
  booktitle = {ICML}, series = {Proceedings of Machine Learning Research}, volume = {267}, year = {2025}, pages = {79115--79135},
  eprint = {2411.04983}, archivePrefix = {arXiv}
}

@misc{murlabadia2026vjepa21,
  author = {Mur-Labadia, Lorenzo and Muckley, Matthew and Bar, Amir and Assran, Mido and Sinha, Koustuv and Rabbat, Mike and LeCun, Yann and Ballas, Nicolas and Bardes, Adrien},
  title  = {{V-JEPA} 2.1: Unlocking Dense Features in Video Self-Supervised Learning},
  year   = {2026}, note = {arXiv:2603.14482}, eprint = {2603.14482}, archivePrefix = {arXiv}
}

@article{murphy1988skill,
  author  = {Murphy, Allan H.},
  title   = {Skill Scores Based on the Mean Square Error and Their Relationships to the Correlation Coefficient},
  journal = {Monthly Weather Review},
  volume  = {116}, number = {12}, pages = {2417--2424}, year = {1988},
  doi     = {10.1175/1520-0493(1988)116<2417:SSBOTM>2.0.CO;2}
}

@misc{surazhsky2026persistence,
  author = {Surazhsky, Michael and Elovici, Yuval and Brafman, Ronen},
  title  = {Persistence Floors: What Copying the Last Frame Already Scores in World-Model Evaluation},
  year   = {2026}, howpublished = {arXiv:2611.39709},
  eprint = {2611.39709}, archivePrefix = {arXiv}
}

@inproceedings{bardes2022vicreg,
  author    = {Bardes, Adrien and Ponce, Jean and LeCun, Yann},
  title     = {{VICReg}: Variance-Invariance-Covariance Regularization for Self-Supervised Learning},
  booktitle = {International Conference on Learning Representations},
  year      = {2022}
}

\appendix
\section{Estimating full-view tokens}
\label{app:maps}
\subsection{Calibration pairs and objectives}

\paragraph{Notation.}
We keep the symbols of Section~\ref{sec:tokens} throughout. A clip has $N$ tokens of dimension
$d$, and the probe has $C$ classes. For one video, $w,f\in\mathbb{R}^{N\times d}$ are the
tokens of the reduced and of the full view, with rows $w_n$ and $f_n$, and $\hat f$ is an
estimate of $f$ computed from $w$. A bar is always a mean over the $N$ positions of one
video: $\bar w$ and $\bar f$ are the pooled embeddings. Means over calibration videos are
written $\langle\cdot\rangle$, and a superscript $i$ indexes calibration videos. The frozen
attentive probe has logits $\ell(\cdot)\in\mathbb{R}^{C}$ and output distribution
$h=\mathrm{softmax}\circ\ell$; its answer on the full view is $p=h(f)$.

\paragraph{The reuse rule.}
Our simplest map adapts the residual reuse rule of \citet{balestriero2026cwm}. Given an
outcome $y$ observed under action $a$, the rule estimates the outcome under $a'$ as
\begin{equation}
  y' \;=\; y + \mu(a') - \mu(a),
  \label{eq:reuse}
\end{equation}
where $\mu(a)$ is the model's prediction of the outcome under action $a$. Here $a$ and $a'$
specify two ways of sampling the same clip, and we take $\mu$ to be the calibration mean of
the embedding of each view.

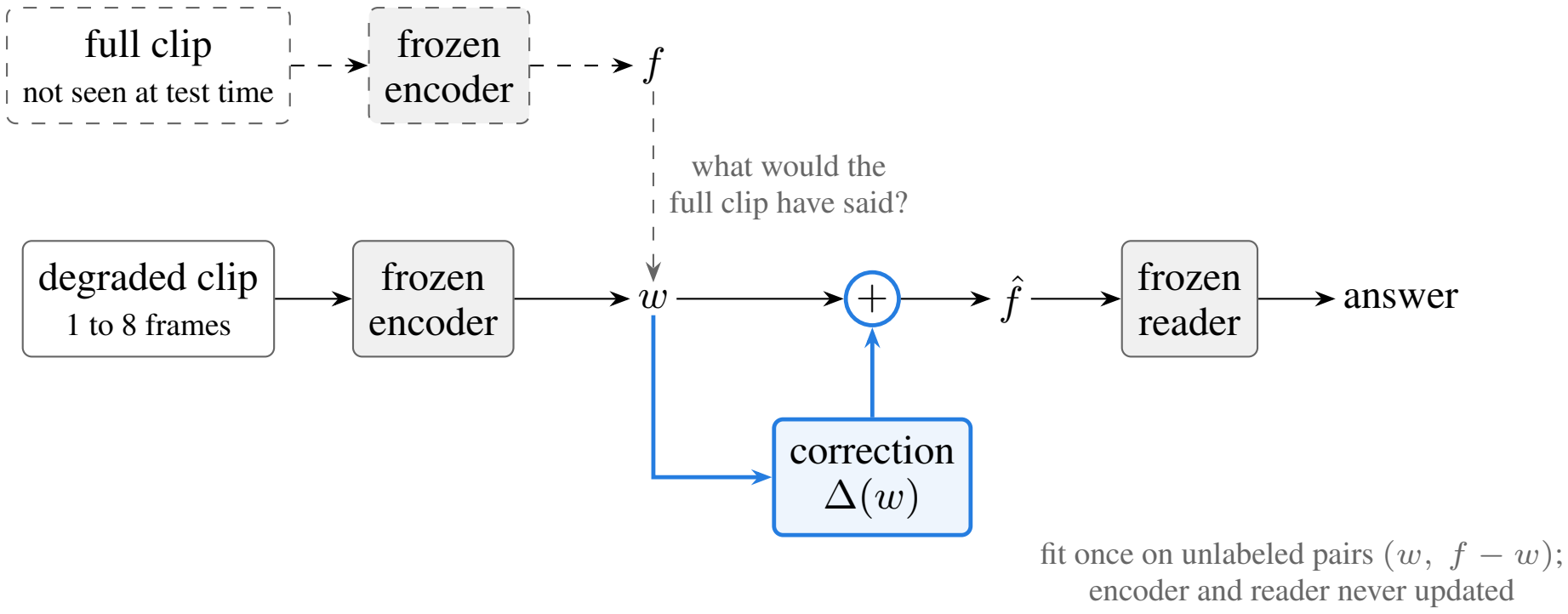
\begin{figure}[!htb]
\centering
\definecolor{rvrblue}{HTML}{257DE0}
\definecolor{rvrmuted}{HTML}{666666}
\begin{tikzpicture}[
    font=\footnotesize, >={Stealth[length=1.6mm]}, node distance=5mm and 6mm,
    box/.style={draw=rvrmuted, rounded corners=2pt, align=center, inner sep=3.5pt, minimum height=9mm},
    frozen/.style={box, fill=black!6},
    ours/.style={box, draw=rvrblue, line width=0.9pt, fill=rvrblue!8},
    lab/.style={font=\scriptsize, text=rvrmuted, align=center},
  ]
  \node[box] (weak) {degraded clip\\ \scriptsize 1 to 8 frames};
  \node[frozen, right=of weak] (enc) {frozen\\encoder};
  \node[right=9mm of enc, inner sep=1.5pt] (zw) {$w$};
  \node[draw=rvrblue, line width=0.9pt, circle, inner sep=0.8pt, right=13mm of zw] (plus) {$+$};
  \node[right=7mm of plus, inner sep=1.5pt] (zh) {$\hat f$};
  \node[frozen, right=7mm of zh] (reader) {frozen\\reader};
  \node[right=6mm of reader, inner sep=1.5pt] (ans) {answer};
  \node[ours, below=7mm of plus] (g) {correction\\$\Delta(w)$};
  \draw[->] (weak) -- (enc);
  \draw[->] (enc) -- (zw);
  \draw[->] (zw) -- (plus);
  \draw[->] (plus) -- (zh);
  \draw[->] (zh) -- (reader);
  \draw[->] (reader) -- (ans);
  \draw[->, rvrblue, line width=0.9pt] (zw.south) |- (g.west);
  \draw[->, rvrblue, line width=0.9pt] (g) -- (plus);
  \node[box, dashed, above=9mm of weak] (full) {full clip\\ \scriptsize not seen at test time};
  \node[frozen, dashed, right=of full] (enc2) {frozen\\encoder};
  \node[inner sep=1.5pt] (zf) at (enc2 -| zw) {$f$};
  \draw[->, dashed] (full) -- (enc2);
  \draw[->, dashed] (enc2) -- (zf);
  \draw[->, dashed, rvrmuted] (zf) -- node[lab, right] {what would the\\full clip have said?} (zw);
  \node[lab, anchor=north west] at ([xshift=4mm, yshift=1mm]g.south east)
    {fit once on unlabeled pairs $(w,\ f-w)$;\\encoder and reader never updated};
\end{tikzpicture}
\caption{The repair. At test time only the degraded clip is encoded; a correction computed
from its embedding is added before the frozen reader (solid). The correction is fit once on
unlabeled videos encoded both ways (dashed), and the corrections of
Eqs.~\eqref{eq:shift}--\eqref{eq:reader} are a constant, a ridge on the reduced view, and a map fit
on the reader's loss.}
\label{fig:schema}
\end{figure}

\paragraph{Views, pairs and corrections.}
The reduced view contains 1, 2, 4 or 8 distinct frames. In a \emph{held} view, we repeat
each frame to fill the original clip length. In a \emph{real} view, the encoder processes
only the selected frames. Encoding both views of calibration video $i$ produces an
unlabeled pair $(w^i,f^i)$. We fit a correction on these pairs and pass its estimate of the
full view to a frozen reader (Fig.~\ref{fig:schema}). On pooled embeddings we consider
\begin{align}
  \text{mean shift:}\quad
    & \hat{\bar f} = \bar w + \bigl\langle \bar f-\bar w\bigr\rangle,
    \label{eq:shift}\\
  \text{pooled residual ridge:}\quad
    & \hat{\bar f} = \bar w + V\,[\xi;1],
    \label{eq:ridge}\\
    & V = \arg\min_V \textstyle\sum_i \bigl\|(\bar f^i-\bar w^i) - V[\xi^i;1]\bigr\|_2^2 + \lambda_V\|V_{:,1:d}\|_F^2,
    \notag
\end{align}
where $\xi$ is $\bar w$ standardized with the calibration mean and standard deviation of
each dimension, and $V\in\mathbb{R}^{d\times(d+1)}$. The penalty covers the first $d$
columns of $V$ and leaves the intercept, its last column, free; $\lambda_V$ is chosen by the
leave-one-out error on the pairs. Equation~\eqref{eq:shift} applies the reuse rule. It
recovers every full embedding exactly if changing the view has the same additive effect on
each video. The pooled residual ridge also estimates a correction specific to the observed
embedding.

On tokens, a correction $\Delta$ gives $\hat f=w+\Delta(w)$. The position shift is
$b_n=w_n+s_n$ with $s_n=\langle f_n-w_n\rangle$. The \emph{token ridge} of
Eq.~\eqref{eq:main-token-map} adds to $b_n$ a linear function of the standardized token
$x_n$ and of its mean over positions $\bar x$. Its matrix $W\in\mathbb{R}^{d\times 2d}$ is
shared across all token positions, and its ridge penalty $\lambda_W$ is chosen by the token
error on held-out calibration videos. The low-rank maps take the same inputs. The
linear head of Section~\ref{sec:tokens} reads $\bar{\hat f}$, the mean over positions of the corrected
tokens; this differs from $\hat{\bar f}$ in Eqs.~\eqref{eq:shift}--\eqref{eq:ridge}, an estimate fitted directly
on pooled embeddings. A correction can also be fitted to the reader's loss:
\begin{equation}
  \min_{\Delta}\ \textstyle\sum_i \mathrm{KL}\bigl(h(f^i)\,\big\|\,h(w^i+\Delta(w^i))\bigr).
  \label{eq:reader}
\end{equation}

\subsection{Closed-form steps on the probe's loss}
\label{app:closed}

We derive the updates used to fit the low-rank map to the frozen probe in
Section~\ref{sec:tokens}. Each update solves a quadratic approximation to the Kullback--Leibler
divergence using the $K=8$ most probable classes. Because the approximation is local, we
accept an update only if it reduces held-out divergence. With the notation above, the
target of Eq.~\eqref{eq:reader} for the low-rank map with coefficients $A$ (Eq.~\ref{eq:lowrank}) is
\begin{equation}
  \min_{A}\ \sum_i \mathrm{KL}\bigl(p^i\,\big\|\,\mathrm{softmax}\,\ell(\hat f^i(A))\bigr).
  \label{eq:kl}
\end{equation}
The quantities $p$, $u_k$, $b$, $\phi_n$, $g_{kn}$ and $\Psi_k$ below depend on the video.
We write them without the superscript $i$ while a single video is concerned and add it when
summing over videos.

\paragraph{Step 1: the metric.}
For logits $\ell(f)+\delta$ the divergence is, to second order,
\begin{align}
  \mathrm{KL}\bigl(p\,\|\,\mathrm{softmax}(\ell(f)+\delta)\bigr)
  &= \tfrac12\,\delta^\top H\,\delta + O(\|\delta\|^3), \notag\\
  H &=\mathrm{diag}(p)-pp^\top=\sum_{c=1}^{C} p_c\,(e_c-p)(e_c-p)^\top .
\end{align}
Here $e_c$ is the $c$-th standard basis vector of $\mathbb{R}^{C}$. The sum over all classes is the exact second-order term. We keep the $K$ most probable classes $c_1,\dots,c_K$ and write
$u_k=\sqrt{p_{c_k}}\,(e_{c_k}-p)$, so that
\begin{equation}
  \mathrm{KL}\ \approx\ \tfrac12\sum_{k=1}^{K}\Bigl(u_k^\top\bigl(\ell(\hat f)-\ell(f)\bigr)\Bigr)^2 .
  \label{eq:dirs}
\end{equation}
Each video has its own $H$: the metric says which changes of the logits matter for the
answer the probe gives on \emph{that} video.

\paragraph{Step 2: the map.}
The correction is added to the position shift and is linear in the unknown
$A\in\mathbb{R}^{m\times 2r}$:
\begin{equation}
  \hat f_n(A) = b_n + P\,A\,\phi_n,\qquad b_n=w_n+s_n,\qquad
  \phi_n=\begin{bmatrix} Q^\top x_n\\ Q^\top \bar x\end{bmatrix}\in\mathbb{R}^{2r}.
  \label{eq:lowrank}
\end{equation}
Here $s_n=\langle f_n-w_n\rangle$, $x_n$ is the
standardized reduced-view token, $\bar x$ its mean over the positions of the video, $Q\in\mathbb{R}^{d\times r}$
the first $r$ principal directions of the reduced-view tokens, and $P\in\mathbb{R}^{d\times m}$ the
first $m$ principal directions of the probe's gradients
$\nabla_{v_n}\bigl(u_k^\top \ell(v)\bigr)$ evaluated at the full tokens $v=f$: the directions of token space the probe reads on full clips. The
gradients of Step~3 are instead taken at $b_n$, where the map is applied; the last
paragraph of this appendix compares the two points. The reduced-view tokens are
standardized with the mean and spread of the calibration tokens. $A$ is shared by all
tokens, positions and videos. We use $r=128$, $m=64$ and $K=8$: $A\in\mathbb{R}^{m\times 2r}$ has 16{,}384 unknowns. There is one
equation for each calibration video and direction, 14{,}400 for the fit on two real frames and 3{,}000 to 11{,}000 on the five-option sets, so the system
is underdetermined and its solution is set by the penalty below.

\paragraph{Step 3: one linear solve.}
Linearize the probe at $b$, the point where the map is applied. With
$g_{kn}=\nabla_{v_n}\bigl(u_k^\top \ell(v)\bigr)\big|_{v=b}\in\mathbb{R}^{d}$,
\begin{equation}
  u_k^\top \ell(\hat f(A))\ \approx\ u_k^\top \ell(b)+\sum_{n} g_{kn}^\top P A\,\phi_n
  \ =\ u_k^\top \ell(b)+A\!:\!\Psi_k,
  \qquad \Psi_k=\sum_n P^\top g_{kn}\,\phi_n^\top .
\end{equation}
Substituting in Eq.~\eqref{eq:dirs}, every video $i$ and direction $k$ gives one scalar
equation $A\!:\!\Psi^i_k = t^i_k$ with
$t^i_k=u_k^{i\top}\bigl(\ell(f^i)-\ell(b^i)\bigr)$, where $A\!:\!\Psi$ is the sum of the products of their entries, and Eq.~\eqref{eq:kl} becomes a least-squares
problem in $\alpha=\mathrm{vec}(A)$, with $\psi=\mathrm{vec}(\Psi)$:
\begin{equation}
  \alpha^\star=\Bigl(\sum_{i,k}\psi^i_k\psi^{i\top}_k+\eta\,\kappa\,I\Bigr)^{-1}\sum_{i,k}\psi^i_k\,t^i_k ,
  \label{eq:gn}
\end{equation}
with $\kappa$ the mean diagonal of the first sum and $\eta$ a damping coefficient. This is one damped Gauss--Newton step on the quadratic approximation, from the
degraded view toward the probe's output on the full one; the penalty applies to the
increment of the step. A calibration video costs $K$
backward passes through the probe for its $\Psi_k$ ($P$ is built once, from about 400
videos); the solve is one Cholesky factorization of a $16{,}384\times16{,}384$ matrix. There is no gradient descent.

\paragraph{Step 4: further steps.}
We take up to three steps, indexed $\tau=0,1,2$, starting from $b^{(0)}=b$. Step $\tau$
repeats Step~3 with the probe linearized at $b^{(\tau)}$, gives a solution $A^{(\tau)}$, and
sets $b^{(\tau+1)}_n=b^{(\tau)}_n+P A^{(\tau)}\phi_n$. Because the map is linear in its
coefficients and $\phi_n$ does not change, the final estimate is
$b^{(3)}=\hat f(A)$ with $A=\sum_\tau A^{(\tau)}$. A step is kept only if it lowers
Eq.~\eqref{eq:kl} on a tenth of the calibration videos held out of the fit, which is also
how $\eta$ is chosen. No label is read at any point.

\paragraph{The same map by gradient descent.}
The comparison of Table~\ref{tab:criteria} minimizes Eq.~\eqref{eq:kl} over the same $A$
with Adam from zero, eight epochs over the calibration videos in batches of eight, a
one-cycle schedule with peak rate $10^{-4}$ or $10^{-3}$; the rate and the epoch are those
with the lowest Eq.~\eqref{eq:kl} on the held-out tenth.

\paragraph{Why the metric does not cancel.}
With one constant, positive definite metric $M$ and an unrestricted, unpenalized linear map, the normal equations
$\sum_i M\,(B\,q_i-o_i)\,q_i^\top=0$ for a map $B$, inputs $q_i$ and targets $o_i$ do not depend on $M$, and the solution is ordinary least
squares on the token error. Here the metric is one per video, has rank at most $K$, couples
all the tokens of the video, and the map is shared and of low rank. The metric then decides
on which token errors the map spends its few directions, and the solution differs: the same
parameterization fit on the squared token error, $\min_A\sum\|P^\top(f_n-b_n)-A\phi_n\|^2$,
gives 73.0\% on the mean of the thirteen settings, and Eq.~\eqref{eq:gn} gives 74.1\% after one step
and 75.9\% after three.

\paragraph{Where to linearize.}
The second-order form taken literally has the gradients at the full tokens and the right
side $\sum_n g_{kn}^\top(f_n-b_n)$. It gives 66.3\%, below the uncorrected view (69.0\%). The degraded tokens can lie far from the full tokens used for this expansion.
Linearizing at the degraded tokens instead evaluates the derivatives at the inputs to
which the correction will be applied. In our experiment, matching the full-view probe
output using this expansion gives higher accuracy.

\section{Related work in detail}
\label{app:related}

We expand on the work closest to the two testbeds: the evaluation of latent forecasts, and
the corrections of Section~\ref{sec:tokens}.

\paragraph{Prediction error and downstream performance.}
\citet{lambert2020objective} describe the mismatch between a model's one-step likelihood
and the control task it serves. For JEPA world models that plan,
\citet{cheung2026onestep} find no correlation between one-step error and planning success
across checkpoints. \citet{min2026lowerror} split the latent error into a common part and a
response to the action, and show a model whose error falls by orders of magnitude while its
success also falls. For frozen feature predictors, \citet{karypidis2025dinoforesight} and
\citet{baldassarre2025back} evaluate forecast features with frozen heads and compare them
with a copy of the last frame. \citet{maheshwari2026persistence} compares V-JEPA~2's
predictor with a copy of the encoded context. The comparison retrieves the future among
windows of the same video under the training loss and does not consider downstream use. On a
frozen video model we add readers that are not distances, a constant prediction as a
control, and a rescaling that moves error and use in opposite directions.

\paragraph{The predictor as a completer.}
\citet{nguyen2026predictor} complete the tokens of spatially masked images with frozen JEPA
predictors and refit a probe for each mask fraction. They note that a probe fitted on full
features collapses on the completed ones. \citet{garrido2024iwm} find that their predictor
must be fine-tuned to help a discriminative task. V-JEPA~2 uses predictor tokens at
evaluation only for anticipation, where they are far weaker than the encoder's tokens. Our frozen-reader experiments extend this comparison to video
(Section~\ref{sec:tokens}). On views with missing frames, the predictor can bring tokens
closer to the full clip's tokens while reducing the released probe's accuracy
(Appendix~\ref{app:pooled}).

\paragraph{Fitting in the reader's metric.}
\citet{csiszarik2021similarity} stitch two networks with a linear layer. They compare a
least-squares fit on the activations with a layer trained through the reading network on
its soft labels. The trained layer is better, clearly so at a fixed low rank, and the
least-squares fit ``is ignorant of the decision boundaries'' of the network that reads it.
We observe a comparable difference between objectives in Section~\ref{sec:tokens}. In an appendix
they also weight the squared error entry by entry with the reading network's gradients, fit
by gradient descent, and report no consistent gain over the unweighted fit. Our map differs
in the metric and in the solver. The metric is the Gauss--Newton form of the reader's output
divergence; there is one per video, and it couples all tokens of the video. Each step is a
quadratic problem solved in closed form with the encoder and the probe frozen
(Appendix~\ref{app:closed}). We did not find such steps elsewhere. On two real frames they
are less accurate than gradient descent on the reader's loss at the same cost
(Table~\ref{tab:criteria}), so we do not present them as an advantage.
\citet{balogh2025stitch} show that a layer fitted through the reading network can leave the
distribution the reader was trained on. In our cross-video retrieval experiment, fitting the correction to the SSv2
probe increases agreement with that probe and reduces agreement with the UCF101 probe
(Appendix~\ref{app:crossvideo}).

\paragraph{Residual reuse for counterfactual prediction.}
\citet{balestriero2026cwm} answer counterfactual questions in a world model by reusing a
residual (Eq.~\eqref{eq:reuse}). The outcome under another action is the observed outcome
plus the difference between two predictions. Their actions are physical controls and their
encoders are frozen image models; an appendix uses a frozen V-JEPA~2. Earlier work already
treats a transformation of the input as an action of a JEPA predictor. In Image World Models
the predictor is conditioned on the parameters of the transformation between source and
target \citep{garrido2024iwm}. In SIE a hypernetwork maps a group element to a linear map in
latent space \citep{garrido2023sie}. Both train the predictor together with the encoder. We
use the number of frames and the resolution as the action of a frozen video encoder, and we
regard this as an analogy. The mean shift of Eq.~\eqref{eq:shift} is the literal instance of
the rule with an empty context. The ridge of Eq.~\eqref{eq:ridge} falls outside the rule
because it conditions on the factual outcome and is fitted on paired outcomes.

\paragraph{Estimating full-view features.}
Paired linear feature estimation has a precedent in speech recognition: SPLICE
\citep{deng2000splice} estimates the clean feature vector from the noisy one using stereo
recordings and keeps the clean acoustic models unchanged. In vision,
\citet{lenc2015understanding} fit a linear map between the features of two versions of an
input, and \citet{kong2017deepscn} learn one linear matrix from partial-video to full-video
features of a frozen network, with labels in the fit and the classifier retrained. The
closest setting is that of \citet{airen2026beyond}, who run a closed-form paired ridge under
a frozen linear probe on corrupted images. As far as their abstract and released code show,
they use the direct form, which collapses with few pairs in their experiments. These
estimators are not ours. We use the residual form, whose penalty shrinks the fitted map
toward the mean shift. Trained modules that map degraded features to clean ones behind a
frozen host exist for low-quality images, fire damage and adversarial perturbations
\citep{wang2020ddp,tiwari2026frm,khan2026purifier}. For fewer frames, \citet{zhang2023ffn}
train one network on several frame counts, and \citet{alrasheed2026robust} evaluate the
frozen V-JEPA~2 encoder with a fixed attentive probe under dropped frames, without a repair.

\section{Forecasting protocols and measurements}
\label{app:further}

\subsection{Cross-video retrieval}
\label{app:crossvideo}
Table~\ref{tab:future} reports results with four distractors chosen by prefix similarity.
We rank targets by token distance, cosine similarity of their mean tokens, or agreement
between the probe's class distributions on the predicted and observed tokens, measured
by KL divergence. Probe~A is the released SSv2 attentive probe. Probe~B was trained on
UCF101 \citep{soomro2012ucf101}. We also fit a position-specific mean shift to the
prefix and add low-rank maps fitted to either squared token error or Probe~A's loss.
With five random candidates the constant retrieves 20.5\% of the SSv2 encoder-space
targets. With all 3{,}550 candidates it retrieves 0.03\%.

\begin{table}[!htb]
\centering\small
\setlength{\tabcolsep}{3.5pt}
\begin{tabular}{lrrrrrrr}
\toprule
 & Token & \multicolumn{4}{c}{SSv2: retrieved by} & K400 & Diving48 \\
\cmidrule(lr){3-6}
Prediction of the future tokens & error & Tokens & Mean token & Probe A & Probe B & Tokens & Tokens \\
\midrule
\multicolumn{8}{l}{\emph{In the predictor's own space: layer-normed targets, L1 (V-JEPA~2's training criterion)}} \\
Mean future (one for all videos) & 0.77 & 9.9 & -- & -- & -- & 10.6 & 16.7 \\
V-JEPA 2 predictor & 0.76 & 87.1 & -- & -- & -- & 82.4 & 30.5 \\
Copied prefix & 1.00 & 89.8 & -- & -- & -- & 84.3 & 26.1 \\
\addlinespace
\multicolumn{8}{l}{\emph{As encoder tokens, the space the released probes read (squared error)}} \\
Mean future (one for all videos) & 0.62 & 9.4 & 8.4 & 18.8 & 15.3 & 9.9 & 16.8 \\
V-JEPA 2 predictor, as is & 0.69 & 33.3 & 91.7 & 21.0 & 60.4 & 33.1 & 21.7 \\
V-JEPA 2, layer norm reversed & 0.60 & 74.8 & 91.7 & 23.0 & 75.3 & 73.8 & 26.8 \\
V-JEPA 2 predictor, rescaled & 0.85 & 92.3 & 94.6 & 36.1 & 84.3 & 87.4 & 36.8 \\
Low-rank map, token error & 0.95 & 81.2 & 92.0 & 43.0 & 86.8 & 78.1 & 24.0 \\
Low-rank map, Probe A's loss & 1.01 & 81.5 & 91.5 & 52.2 & 84.5 & 78.0 & 23.8 \\
Prefix + mean shift & 0.98 & 81.5 & 91.5 & 56.8 & 86.3 & 77.9 & 23.6 \\
Copied prefix & 1.00 & 80.0 & 90.6 & 56.4 & 84.2 & 77.5 & 23.9 \\
\bottomrule
\end{tabular}

\caption{Cross-video retrieval from the prefix (ViT-L, mean over two horizons; 3{,}550 SSv2,
3{,}994 Kinetics-400 and 3{,}016 Diving48 test videos). Relative error on SSv2 uses the copied
prefix as reference. Retrieval: correct choices (\%) among the true future and four
prefix-matched distractors. Top: L1 on layer-normalized tokens. Bottom: encoder tokens, ranked
by squared token distance, cosine similarity of mean tokens, or agreement between the indicated
probe's output distributions. Among the low-rank maps, fitting to Probe~A's loss adds 9.3 points
of agreement with Probe~A and loses 2.2 with Probe~B.}
\label{tab:future}
\end{table}

With four prefix-matched distractors under L1 the predictor's paired differences from the
copy are $-2.7$ points \ci{-3.4}{-2.0} on SSv2, $-1.9$ \ci{-2.7}{-1.1} on Kinetics-400
and $+4.4$ \ci{+3.0}{+5.8} on Diving48. The constant and predictor have relative L1 errors
of 0.77 and 0.75 on Kinetics-400 and 0.70 and 0.74 on Diving48. On SSv2, rescaling adds
2.9 points \ci{+2.4}{+3.4} to five-candidate retrieval by cosine similarity and improves
both measures of probe agreement (Table~\ref{tab:future}).

\finding{Reversing layer normalization.}
For each predicted token, we restore the mean and standard deviation of the prefix
token at the same position. This gives the lowest relative squared error among
video-dependent predictions (0.60). Retrieval remains below the copied prefix, both
with four prefix-matched distractors (74.8\% versus 80.0\%) and with all futures
(36.1\% versus 55.0\%). Matching only the per-dimension standard deviations of the
observed futures gives relative error 1.15 and five-candidate retrieval of 88.4\%.

\finding{The constant's error from the correlation of prefix and future.}
Let $X$ be a prefix token and $Y$ the future token at the same position, with means
$\mu_X,\mu_Y$ over videos. Then
$\mathbb{E}\|Y-X\|^2=\mathbb{E}\|Y-\mu_Y\|^2+\mathbb{E}\|X-\mu_X\|^2+\|\mu_Y-\mu_X\|^2
-2\,\mathbb{E}\bigl[(X-\mu_X)^\top(Y-\mu_Y)\bigr]$. With equal means and variances and
correlation $\rho$ this is $2(1-\rho)\,\mathbb{E}\|Y-\mu_Y\|^2$, so the constant $\mu_Y$
has squared error $1/(2(1-\rho))$ relative to the copy, and an L1 ratio of
$1/\sqrt{2(1-\rho)}$ if the two residuals are Gaussian. For Table~\ref{tab:rho}, we estimate means on calibration videos and compute $\rho$ over all token entries. 
In encoder space the prefix has lower variance than the future
(ratio 0.85--0.97), violating the equal-variance assumption of Section~\ref{sec:future}.

\begin{table}[!htb]
\centering\small
\begin{tabular}{llrrrrr}
\toprule
 & & & \multicolumn{2}{c}{L1, constant over copy} & \multicolumn{2}{c}{Squared, constant over copy} \\
\cmidrule(lr){4-5}\cmidrule(lr){6-7}
Dataset & Token space & $\rho$ & observed & from $\rho$ & observed & from $\rho$ \\
\midrule
SSv2 & layer-normalized & 0.16 & 0.772 & 0.773 & 0.593 & 0.598 \\
 & encoder & 0.16 & 0.789 & 0.773 & 0.622 & 0.598 \\
Kinetics-400 & layer-normalized & 0.16 & 0.771 & 0.771 & 0.594 & 0.595 \\
 & encoder & 0.16 & 0.786 & 0.772 & 0.621 & 0.597 \\
Diving48 & layer-normalized & 0.03 & 0.701 & 0.716 & 0.482 & 0.513 \\
 & encoder & 0.03 & 0.714 & 0.716 & 0.502 & 0.513 \\
\bottomrule
\end{tabular}

\caption{Correlation $\rho$ between prefix and future tokens in the two-segment protocol,
and the constant's error relative to the copied prefix: observed, and predicted from
$\rho$ as $1/\sqrt{2(1-\rho)}$ (L1) and $1/(2(1-\rho))$ (squared). Means over the near and
far horizons.}
\label{tab:rho}
\end{table}

\finding{Encoder size.}
Of 4{,}500 sampled SSv2 videos, 3{,}959 have at least 32 frames. We use half for testing
with the ViT-H and ViT-g encoders and their released predictors. Relative L1 errors for
the constant and predictor are 0.75 and 0.74 on ViT-H, and 0.76 and 0.75 on ViT-g.
The constant retrieves the correct future in 11.5\% and 12.6\% of cases, respectively.
The predictor's five-candidate retrieval differs from the prefix by $-0.9$ points
\ci{-1.8}{+0.1} on ViT-H and $-5.1$ \ci{-6.4}{-3.9} on ViT-g. Rescaling increases
relative squared error from 0.65 to 0.83 and from 0.69 to 0.84. All-candidate retrieval
then reaches 87.1\% and 81.1\%, compared with 56.3\% and 51.6\% for the prefix.

\finding{Separately encoded targets.} On SSv2 the constant and predictor each have
relative L1 error 0.79 when each future is encoded without the prefix.

With separately encoded SSv2 targets, the predictor's five-candidate retrieval differences
relative to the copied prefix are $-4.9$ points \ci{-5.8}{-3.9} near and $-7.0$
\ci{-8.1}{-5.9} far. For the rescaled predictor across all futures, the gains are
$+14.4$ \ci{+13.1}{+15.7} and $+18.1$ \ci{+16.7}{+19.5}. On jointly encoded targets
the predictor retrieves both requested horizons correctly under L1 in 21.3\% of videos.

\begin{table}[!htb]
\centering\footnotesize
\setlength{\tabcolsep}{3pt}
\resizebox{\linewidth}{!}{\begin{tabular}{lrrrrr}
\toprule
All test futures, L1 on layer-normalized tokens (\%) & Futures & Predictor & Copied prefix & Difference & Constant \\
\midrule
SSv2 & 3{,}550 & 65.0 & 80.1 & $-$15.1 \ci{$-$16.2}{$-$14.0} & 0.03 \\
Kinetics-400 & 3{,}994 & 63.6 & 72.8 & $-$9.2 \ci{$-$10.2}{$-$8.2} & 0.03 \\
Diving48 & 3{,}016 & 3.1 & 3.0 & +0.2 \ci{$-$0.3}{+0.6} & 0.03 \\
\addlinespace
SSv2, 16-frame prefix & 3{,}550 & 81.0 & 82.4 & $-$1.4 \ci{$-$2.3}{$-$0.6} & 0.03 \\
SSv2, second quarter as prefix & 3{,}550 & 72.5 & 83.4 & $-$10.9 \ci{$-$12.0}{$-$9.9} & 0.03 \\
Diving48, 16-frame prefix & 3{,}016 & 6.8 & 2.9 & +3.8 \ci{+3.2}{+4.4} & 0.03 \\
\bottomrule
\end{tabular}
}
\caption{Cross-video retrieval among all test futures in the predictor's training space
(V-JEPA~2 ViT-L, mean over two horizons). Candidates are the layer-normalized future tokens
of every test video, ranked by L1 distance. The copied prefix is layer-normalized; the
constant is the calibration mean of the layer-normalized future tokens. Differences are paired
over test videos. Lower rows: the uniform-spacing protocols of Table~\ref{tab:uniform}.}
\label{tab:nativeall}
\end{table}

\finding{All-candidate retrieval in the predictor's training space.}
The all-candidate comparison of Section~\ref{sec:future} uses squared distance on encoder tokens,
where the unscaled predictor retrieves 0.4\% of SSv2 futures. Table~\ref{tab:nativeall}
repeats the search under L1 on layer-normalized tokens. There the unscaled predictor
retrieves 65.0\%, so the 0.4\% reflects the scale mismatch between the predictor's outputs
and the encoder tokens. The predictor's relative error is 0.76, yet it retrieves the correct
video less often than the copied prefix on SSv2 ($-15.1$ points) and Kinetics-400 ($-9.2$);
on Diving48 the two are level. The constant, with a relative error of 0.77, is at chance.
Under squared distance on the same layer-normalized tokens the SSv2 difference is $-3.1$ points
\ci{-4.1}{-2.1}. With sixteen prefix frames the L1 difference shrinks to $-1.4$ points, and
with the second quarter alone it is $-10.9$, so the amount of context accounts for the
change, as in Table~\ref{tab:uniform}. The rescaled predictor's 86.2\% in encoder space
remains above the copied prefix in either space (55.0\% and 80.1\%).

\subsection{Horizon retrieval and sampling protocols}
\label{app:horizonchecks}

\begin{table}[!htb]
\centering\small
\setlength{\tabcolsep}{5pt}
\begin{tabular}{lrrr}
\toprule
Right horizon (\%) & SSv2 & Diving48 & Kinetics-400 \\
\midrule
\multicolumn{4}{l}{\emph{V-JEPA~2: the video's near and far futures, each encoded alone (chance 50)}} \\
Predictor, its criterion (L1) & 49.6 & 51.9 & 50.7 \\
Constant for each horizon, L1 & 51.5 & 83.6 & 50.1 \\
Predictor, cosine of mean tokens & 49.8 & 54.8 & 50.0 \\
Predictor rescaled, cosine & 51.5 & 68.7 & 50.0 \\
Constant for each horizon, cosine & 53.8 & 83.2 & 50.0 \\
Ridge fit on unlabeled videos, cosine & 60.0 & 96.6 & 51.4 \\
\addlinespace
\multicolumn{4}{l}{\emph{DINO-Foresight: the video's next six frames (chance 16.7)}} \\
Last frame held & 16.7 & 16.7 & 16.7 \\
Constant for each step & 16.8 & 21.6 & 16.6 \\
Predictor & 17.1 & 43.1 & 16.9 \\
\bottomrule
\end{tabular}

\caption{How often the prediction made for a horizon is the closest to that horizon's future,
among futures of the same video. V-JEPA~2: 3{,}550, 3{,}016 and 3{,}994 test videos, mean of two
horizons. DINO-Foresight (trained on each dataset; 3{,}955, 979 and 3{,}993 test videos): mean of six
rollout steps.}
\label{tab:horizon}
\end{table}

Table~\ref{tab:within} in the main text gives the corresponding SSv2 results.

The ridge in Table~\ref{tab:within} estimates the target-minus-prefix residual from
the prefix token and the video's mean prefix token. We select its penalty on held-out
calibration videos.

\finding{Horizon-specific accuracy across datasets.}
On jointly encoded SSv2 targets, the rescaled predictor exceeds the horizon-specific
constant by 14.0 points under squared error \ci{+13.1}{+14.9}. The constant leads under
cosine similarity (Table~\ref{tab:within}). Uniform frame spacing removes the squared-error
advantage (Table~\ref{tab:uniform}). On independently encoded SSv2 targets, the ridge
correctly retrieves 77.0\% of near and 43.0\% of far segments.

On independently encoded Diving48 targets, predictor accuracy is 51.9\% under L1
\ci{51.3}{52.5}, 50.1\% under squared error and 54.8\% under cosine similarity
\ci{54.3}{55.4}. With cosine similarity, 9.6\% of videos have both requests correct.
Rescaling raises mean cosine retrieval accuracy to 68.7\%. The horizon-specific constant
reaches 83.2\% (both requests correct on 66.6\% of videos) and the ridge reaches 96.6\%
\ci{96.2}{97.1} (both correct on 93.3\%). On joint targets under L1, the predictor
reaches 63.6\% and the constant 96.0\%. On Kinetics-400, predictor accuracy ranges from
50.0\% to 50.7\%, compared with 50.0\% for the constant and 51.4\% for the ridge.

\finding{Testing whether temporal order is identifiable from the observed segments.}
We train a classifier with one hidden layer on the calibration videos. It receives
the prefix mean token and the mean tokens of two independently encoded futures in
random order. On 3{,}550 SSv2 test videos it identifies the earlier segment with
89.2\% accuracy \ci{88.2}{90.2}. Omitting the prefix gives 88.5\%, indicating that
the futures carry most of the information needed to order them.

We stratify the horizon test by the classifier's probability for the correct order.
Among 2{,}219 videos above 0.9, the predictor reaches 49.3\% under L1
\ci{48.7}{49.8} and 49.4\% under cosine similarity. Under cosine similarity the
constant reaches 56.1\% and the ridge 63.8\% \ci{62.8}{64.8}. The ridge identifies
both horizons on 28.0\% of these videos, compared with 1.6\% for the predictor under
cosine similarity and 3.0\% under L1. At a threshold of 0.99 (1{,}255 videos), cosine
retrieval accuracies are 49.0\%, 57.5\% and 66.6\% \ci{65.2}{67.9} for the predictor,
constant and ridge. On 522 uncertain cases (probability below 0.6), the corresponding
accuracies are 49.7\%, 47.7\% and 49.9\%.

\finding{Horizon retrieval with the prefix as a third candidate.}
We add the prefix to the two future segments in Table~\ref{tab:within} (chance 33\%).
For separately encoded candidates, predictor accuracy is 17.6\% under L1, 29.7\%
under squared error and 3.9\% under cosine similarity. The horizon-specific constant
reaches 40.7\%, 38.7\% and 38.7\%, respectively. The ridge starts from the prefix tokens
and retrieves the correct future in only 0.4\% of requests under squared error and 9.2\%
under cosine similarity. The prefix is closer to the near future than to the far future
on 63\% of videos.

With jointly encoded targets, predictor accuracy is 27.9\% under L1, 0.6\% under
squared error (15.8\% after rescaling), and 45.4\% under cosine similarity. The
constant reaches 34.5\%, 5.9\% and 66.3\%, respectively. The ridge reaches 62.3\%
under cosine similarity.

\begin{table}[!htb]
\centering\small
\setlength{\tabcolsep}{4pt}
\resizebox{\linewidth}{!}{\begin{tabular}{lrrrrr}
\toprule
 & \multicolumn{3}{c}{SSv2} & \multicolumn{2}{c}{Diving48} \\
\cmidrule(lr){2-4}\cmidrule(lr){5-6}
Prefix & first half, & first half, & second quarter, & first half, & first half, \\
 & 8 frames & 16 frames & 8 frames & 8 frames & 16 frames \\
Frame step of the joint clip & changes & uniform & uniform & changes & uniform \\
\midrule
\multicolumn{6}{l}{\emph{Error under the training loss, over the prefix's}} \\
Constant & 0.77 & 0.77 & 0.77 & 0.70 & 0.70 \\
Predictor & 0.76 & 0.75 & 0.76 & 0.74 & 0.73 \\
\multicolumn{6}{l}{\emph{Right continuation among five, training loss (\%)}} \\
Constant & 9.9 & 10.1 & 10.4 & 16.7 & 16.4 \\
Predictor & 87.1 & 90.8 & 88.8 & 30.5 & 37.2 \\
Prefix & 89.8 & 90.4 & 90.8 & 26.1 & 26.9 \\
\multicolumn{6}{l}{\emph{Right continuation among all test futures, encoder tokens (\%)}} \\
Predictor, rescaled & 86.2 & 90.6 & 89.0 & 8.9 & 17.2 \\
Prefix & 55.0 & 61.6 & 63.4 & 2.0 & 2.2 \\
\multicolumn{6}{l}{\emph{Right horizon inside the video, joint targets (\%)}} \\
Predictor, training loss & 59.9 & 54.4 & 59.1 & 63.6 & 64.8 \\
Constant for each horizon, training loss & 74.3 & 87.8 & 72.7 & 96.0 & 95.7 \\
Predictor rescaled, squared error & 70.3 & 68.7 & 70.3 & 75.6 & 77.6 \\
Constant for each horizon, squared error & 56.3 & 69.4 & 55.7 & 86.6 & 89.3 \\
\multicolumn{6}{l}{\emph{Right horizon inside the video, each future encoded alone, cosine (\%)}} \\
Predictor & 49.8 & 51.0 & 49.8 & 54.8 & 52.6 \\
Predictor, rescaled & 51.5 & 51.5 & 50.9 & 68.7 & 66.5 \\
Constant for each horizon & 53.8 & 53.8 & 53.8 & 83.2 & 83.2 \\
Ridge fit on unlabeled videos & 60.0 & 59.8 & 59.7 & 96.6 & 97.1 \\
\bottomrule
\end{tabular}
}
\caption{The first testbed with uniform frame spacing (V-JEPA~2 ViT-L; the same videos,
split and futures in every column; 3{,}550 SSv2 and 3{,}016 Diving48 test videos). The first
column of each dataset is the main protocol. With sixteen prefix frames, the 32 jointly
encoded frames are uniformly spaced, and the copied prefix consists of temporal positions
2, 4, 6 and 8. With the second quarter alone as the prefix, the 24 frames are uniformly
spaced and the context is half as long. Constants, rescaling statistics and ridges are
refitted on the calibration videos of each column. The separately encoded futures are the
same in every column; the predictions compared with them differ.}
\label{tab:uniform}
\end{table}

\finding{Sensitivity to frame spacing and context length.}
In the main protocol, the prefix is sampled at half the future frame rate. We repeat
the experiment with uniform spacing under two conditions: sixteen prefix frames, or
eight frames from the second quarter of the video. The latter retains the original
context frame count. Before running the sixteen-frame SSv2 experiment, we specified
three checks (Table~\ref{tab:uniform}). First, the constant's relative L1 error should
be within 0.02 of the predictor's (observed 0.77 versus 0.75). Second, the rescaled
predictor should rank first on all-candidate retrieval (90.6\% versus 61.6\% for
the prefix). Third, the predictor should fall below the horizon-specific constant on
joint targets under L1 (54.4\% versus 87.8\%, paired difference $-33.3$ points
\ci{-34.2}{-32.3}). All three checks hold. The shorter uniform context reproduces
the main pattern, and the sixteen-frame Diving48 comparison is consistent with it.

The longer context changes three comparisons. Five-candidate retrieval under L1 is now
similar for predictor and prefix ($+0.4$ points \ci{-0.3}{+1.0}, compared with $-2.7$
in the main protocol and $-2.1$ with the second quarter alone). Under squared error
on joint targets, the rescaled predictor's advantage over the constant falls from
$+14.0$ to $-0.7$ points \ci{-1.8}{+0.5}. With separate targets, predictor accuracy
under L1 increases from 49.6\% to 52.0\%, but both requests still select the same
segment on 91.8\% of videos.

\begin{table}[!htb]
\centering\small
\setlength{\tabcolsep}{4pt}
\begin{tabular}{lrr}
\toprule
 & Kinetics-400 & Diving48 \\
Test videos & 3{,}816 & 499 \\
\midrule
\multicolumn{3}{l}{\emph{Error under the training loss, over the copied context's}} \\
Constant & 0.78 & 0.72 \\
Predictor & 0.78 & 0.76 \\
\multicolumn{3}{l}{\emph{Right continuation among all test futures, training loss (\%)}} \\
Constant & 0.03 & 0.20 \\
Predictor & 76.2 & 15.8 \\
Copied context & 71.3 & 13.6 \\
Predictor $-$ copied context & +4.8 \ci{+3.9}{+5.8} & +2.2 \ci{+0.3}{+4.2} \\
\multicolumn{3}{l}{\emph{Right continuation among all test futures, encoder tokens, squared distance (\%)}} \\
Predictor & 1.8 & 2.8 \\
Predictor, rescaled & 85.3 & 23.3 \\
Copied context & 63.0 & 13.0 \\
\multicolumn{3}{l}{\emph{Right horizon inside the video, joint targets, training loss (\%)}} \\
Predictor & 52.4 & 54.5 \\
Constant for each horizon & 81.1 & 87.4 \\
Predictor $-$ constant & $-$28.8 \ci{$-$29.7}{$-$27.8} & $-$32.9 \ci{$-$35.3}{$-$30.5} \\
Predictor: same candidate for both requests & 93.2 & 87.4 \\
\multicolumn{3}{l}{\emph{Right horizon inside the video, joint targets, cosine of mean tokens (\%)}} \\
Predictor & 50.9 & 52.7 \\
Predictor, rescaled & 71.1 & 82.6 \\
Constant for each horizon & 92.1 & 93.6 \\
Ridge fit on unlabeled videos & 92.2 & 96.4 \\
\multicolumn{3}{l}{\emph{Right horizon inside the video, each target encoded alone (\%)}} \\
Predictor, training loss & 50.0 & 52.9 \\
Constant for each horizon, training loss & 50.0 & 64.7 \\
Predictor: same candidate for both requests & 95.2 & 91.0 \\
Predictor rescaled, cosine & 50.3 & 57.8 \\
Constant for each horizon, cosine & 50.0 & 62.4 \\
Ridge fit on unlabeled videos, cosine & 50.6 & 79.5 \\
Ridge: same candidate for both requests & 90.0 & 34.7 \\
\bottomrule
\end{tabular}

\caption{The controls in V-JEPA~2's anticipation protocol (ViT-L): 32 context frames at
8~fps, and as targets the tubelets starting one and two seconds after the context ends, read
from the joint encoding of the 50 frames, or each encoded alone (last rows). The predictor is called once per horizon with the
context tokens and the mask tokens of the target tubelet. The copied context is the last
context tubelet. Values are means over the two horizons; differences are paired over test
videos. Videos shorter than 6.25~s are excluded, which leaves few Diving48 videos and rules
out SSv2. Constants, rescaling statistics and ridges are fitted on the calibration videos of
this protocol.}
\label{tab:anticip}
\end{table}

\finding{Anticipation protocol.}
Two of three prespecified checks hold on Kinetics-400
(Table~\ref{tab:anticip}). The constant's relative L1 error
is within 0.02 of the predictor's, and the horizon-specific
constant outperforms the predictor on jointly encoded targets
under L1. Contrary to our expectation, the predictor exceeds
the copied context in all-candidate retrieval by 4.8 points
\ci{+3.9}{+5.8}.

\subsection{DINO-Foresight training and rollout}
\label{app:dino}

The encoder is DINOv2 ViT-B/14 with registers at $224\times224$, layers 2, 5, 8 and 11
concatenated and reduced by PCA to 1{,}152 dimensions, as in \citet{karypidis2025dinoforesight}. The predictor receives four context frames spaced approximately 0.17~s apart. The
sampling stride is two frames on SSv2 and four on Diving48. On Kinetics-400, we set the
stride in frames to one sixth of the source frame rate in frames per second. The predictor
forecasts the features of the next frame on the same sampling grid. We roll it out for six
steps using the midterm procedure of \citet{karypidis2025dinoforesight}, which stops at
three. The released predictor was trained on driving videos. We train separate
predictors on SSv2, Diving48 and Kinetics-400 using the published settings.
On Kinetics-400, mean within-video retrieval is 16.9\%.

\begin{table}[!htb]
\centering\small
\setlength{\tabcolsep}{4pt}
\begin{tabular}{lrrrrrrrrr}
\toprule
 & \multicolumn{3}{c}{Error (their loss)} & \multicolumn{3}{c}{Among all videos (\%)} & \multicolumn{3}{c}{Inside the video (\%)} \\
\cmidrule(lr){2-4}\cmidrule(lr){5-7}\cmidrule(lr){8-10}
Rollout steps & 1 & 3 & 6 & 1 & 3 & 6 & 1 & 3 & 6 \\
\midrule
\multicolumn{10}{l}{\emph{SSv2, 3{,}955 test videos}} \\
Constant (mean future) & 1.40 & 1.08 & 0.97 & 0.0 & 0.0 & 0.0 & 22.2 & 13.2 & 21.9 \\
Last frame held & 1.00 & 1.00 & 1.00 & 99.5 & 96.2 & 91.7 & 90.5 & 2.3 & 1.2 \\
DINO-Foresight predictor & 0.83 & 0.84 & 0.85 & 99.6 & 96.4 & 92.1 & 91.8 & 2.6 & 0.9 \\
Predictor, rescaled & 0.90 & 0.92 & 0.93 & 99.6 & 96.8 & 92.8 & 92.0 & 2.5 & 0.9 \\
\addlinespace
\multicolumn{10}{l}{\emph{Diving48, 979 test videos}} \\
Constant (mean future) & 0.89 & 0.78 & 0.73 & 0.1 & 0.1 & 0.1 & 30.6 & 14.8 & 38.0 \\
Last frame held & 1.00 & 1.00 & 1.00 & 45.4 & 20.7 & 11.2 & 88.5 & 1.8 & 1.0 \\
DINO-Foresight predictor & 0.68 & 0.73 & 0.77 & 94.0 & 51.6 & 19.4 & 97.9 & 37.6 & 19.9 \\
Predictor, rescaled & 0.79 & 0.87 & 0.92 & 94.4 & 52.2 & 20.3 & 97.9 & 37.6 & 20.5 \\
\addlinespace
\multicolumn{10}{l}{\emph{Kinetics-400, 3{,}993 test videos}} \\
Constant (mean future) & 1.37 & 1.08 & 0.98 & 0.0 & 0.0 & 0.0 & 23.0 & 13.6 & 21.5 \\
Last frame held & 1.00 & 1.00 & 1.00 & 98.8 & 95.7 & 90.4 & 89.3 & 2.7 & 1.6 \\
DINO-Foresight predictor & 0.81 & 0.89 & 0.88 & 98.9 & 90.0 & 86.2 & 91.1 & 2.4 & 1.8 \\
Predictor, rescaled & 0.89 & 0.93 & 0.93 & 98.9 & 90.8 & 86.7 & 91.2 & 2.3 & 1.7 \\
\bottomrule
\end{tabular}

\caption{DINO-Foresight, trained with its authors' code on 8{,}265 SSv2, 3{,}874 Diving48
and 11{,}287 Kinetics-400 training videos (37{,}000 steps at batch size 64, as in their
run). Error: their SmoothL1 loss on the PCA features, relative to copying the last context
frame. Among all videos: how often the prediction is closest to its own video's frame at
that step. Inside the video: how often it is closest to the frame at the requested step
among the video's six future frames (chance 16.7\%; Table~\ref{tab:horizon} gives means
over the six steps).}
\label{tab:dinof}
\end{table}

\begin{table}[!htb]
\centering\small
\setlength{\tabcolsep}{4pt}
\begin{tabular}{lrrrrrrrrr}
\toprule
 & \multicolumn{3}{c}{Error (their loss)} & \multicolumn{3}{c}{Among all videos (\%)} & \multicolumn{3}{c}{Inside the video (\%)} \\
\cmidrule(lr){2-4}\cmidrule(lr){5-7}\cmidrule(lr){8-10}
Training steps & 1 & 3 & 6 & 1 & 3 & 6 & mean & 3 & 6 \\
\midrule
\multicolumn{10}{l}{\emph{Diving48, second run}} \\
3{,}000 & 0.74 & 0.77 & 0.81 & 90.2 & 41.2 & 12.3 & 37.6 & 26.5 & 27.3 \\
9{,}000 & 0.70 & 0.74 & 0.78 & 93.4 & 46.5 & 18.0 & 44.5 & 36.4 & 32.5 \\
18{,}000 & 0.68 & 0.74 & 0.78 & 94.6 & 53.1 & 18.1 & 47.1 & 39.4 & 35.3 \\
27{,}000 & 0.67 & 0.73 & 0.77 & 94.2 & 53.2 & 22.1 & 49.1 & 40.1 & 40.8 \\
36{,}000 & 0.67 & 0.73 & 0.77 & 94.5 & 52.9 & 20.2 & 50.1 & 42.0 & 39.7 \\
\addlinespace
\multicolumn{10}{l}{\emph{Diving48, third run (seed 2)}} \\
3{,}000 & 0.74 & 0.77 & 0.80 & 88.1 & 41.3 & 13.1 & 37.7 & 28.0 & 20.2 \\
9{,}000 & 0.71 & 0.75 & 0.79 & 92.7 & 41.8 & 15.4 & 40.9 & 27.3 & 37.0 \\
18{,}000 & 0.68 & 0.74 & 0.78 & 94.0 & 52.9 & 19.9 & 49.4 & 42.1 & 39.1 \\
27{,}000 & 0.67 & 0.73 & 0.77 & 93.9 & 55.3 & 22.5 & 50.8 & 44.9 & 40.7 \\
36{,}000 & 0.66 & 0.73 & 0.77 & 94.6 & 56.4 & 22.1 & 51.0 & 45.1 & 40.3 \\
\addlinespace
\multicolumn{10}{l}{\emph{Diving48, fourth run (seed 1), diverged}} \\
3{,}000 & 0.73 & 0.76 & 0.80 & 91.0 & 46.2 & 17.0 & 41.3 & 34.1 & 23.5 \\
9{,}000 & 0.77 & 0.76 & 0.77 & 85.5 & 28.0 & 12.8 & 37.1 & 20.3 & 39.1 \\
18{,}000 & 0.92 & 0.81 & 0.79 & 8.2 & 5.0 & 0.6 & 15.9 & 7.3 & 5.8 \\
27{,}000 & 3.44 & 2.93 & 2.92 & 0.3 & 0.1 & 0.1 & 17.3 & 13.7 & 10.3 \\
36{,}000 & 0.90 & 0.79 & 0.75 & 0.3 & 0.4 & 0.2 & 17.2 & 12.6 & 22.2 \\
\addlinespace
Diving48, first run (Table~\ref{tab:dinof}) & 0.68 & 0.73 & 0.77 & 94.0 & 51.6 & 19.4 & 43.1 & 37.6 & 19.9 \\
Diving48, constant for each step & 0.89 & 0.78 & 0.73 & 0.1 & 0.1 & 0.1 & 21.6 & 14.8 & 38.0 \\
\addlinespace
\multicolumn{10}{l}{\emph{SSv2}} \\
3{,}000 & 0.89 & 0.91 & 0.99 & 99.2 & 95.8 & 91.1 & 16.8 & 2.4 & 1.3 \\
9{,}000 & 0.86 & 0.88 & 0.96 & 99.4 & 96.1 & 91.6 & 16.7 & 2.0 & 0.9 \\
18{,}000 & 0.84 & 0.85 & 0.88 & 99.4 & 96.2 & 91.7 & 16.8 & 2.2 & 1.0 \\
27{,}000 & 0.83 & 0.84 & 0.88 & 99.5 & 96.6 & 92.1 & 17.0 & 2.4 & 1.0 \\
36{,}000 & 0.83 & 0.84 & 0.85 & 99.5 & 96.4 & 92.2 & 17.1 & 2.6 & 0.9 \\
SSv2, constant for each step & 1.40 & 1.08 & 0.97 & 0.0 & 0.0 & 0.0 & 16.8 & 13.2 & 21.9 \\
\bottomrule
\end{tabular}

\caption{DINO-Foresight during further training runs with the same settings: three on
Diving48 (the second with the default seed, the third and fourth with seeds 2 and 1) and
one on SSv2. Weights are saved every 3{,}000 steps; five of twelve checkpoints are shown
(979 Diving48 and 3{,}955 SSv2 test videos; columns as in Table~\ref{tab:dinof}, with the
within-video mean over six steps). Across the twelve checkpoints, the Spearman correlation
of mean error with retrieval among all videos and with within-video retrieval is $-0.89$
and $-0.97$ in the second run and $-0.94$ and $-0.95$ in the third. The first three runs
exceed chance on the within-video mean (43.1\%, 50.1\% and 51.0\%; chance 16.7\%). At the
sixth step the first run ends at 19.9\% and the other two at 39.7\% and 40.3\%, compared
with 38.0\% for the constant.}
\label{tab:traj}
\end{table}

The fourth Diving48 run diverges: its validation loss rises after 6{,}000 steps, and from
15{,}000 steps retrieval among all videos is below 2\% and within-video retrieval is at
chance. Its last checkpoint has errors close to the constant's at every step. At the sixth
step its relative loss is lower than that of the healthy runs (0.75 versus 0.77--0.78)
while it retrieves its video's frame on 0.2\% of requests. The correlations across its
checkpoints ($-0.93$ and $-0.76$) mostly reflect the contrast between checkpoints before
and after the collapse. On SSv2 the mean error falls by about 10\% between the first and
last checkpoints, retrieval among all videos is above 91\% at every step from the first
checkpoint, and within-video retrieval stays between 16.7\% and 17.1\%.

At the sixth step on Diving48, the constant has lower relative loss than the first
trained predictor (0.73 versus 0.77), but retrieves its video's frame less often among
all videos (0.1\% versus 19.4\%). At the first step the predictor retrieves 94.0\%
against 45.4\% for the last frame. On SSv2, within-video retrieval falls from 91.8\% at
step one to 0.9\% at step six, close to the values for the copied last frame.

\subsection{Action recognition from forecasts}
\label{app:action}
For the main SSv2 probe comparison we initialize from the released attentive probe and
refit to each input on 3{,}195 labeled videos. We hold out a further tenth of the
calibration videos for stopping and average over three seeds. Repeating the prefix and
appending a constant both match prefix-only accuracy.
Appending both observed futures gains
16.2 points \ci{+15.0}{+17.6} over the prefix. Replacing the video's own
continuation with another video's reduces accuracy by 49.6 points \ci{+48.1}{+51.2}
for observed futures, 0.2 points \ci{-0.1}{+0.5} for raw predictions and 2.6 points
\ci{+1.8}{+3.4} for rescaled predictions.

A forecast is a function of the prefix and can make its information easier for a probe
to use. We therefore compare probes that receive only the prefix, the observed near
future, or its prediction. On the same videos and seeds, the separately trained prefix
probe reaches 56.2\%. The observed future gives 62.4\%, the prediction 24.9\%, and the
rescaled prediction 32.0\%. All exceed chance (0.6\%). The predicted future remains
below the prefix with more labels and across encoder sizes. A linear head on the rescaled
far prediction, however, outperforms the same head on the prefix.
With the near future alone, the unscaled and rescaled predictions fall below the separately
trained prefix probe by 31.3 points \ci{-32.9}{-29.7} and 24.1 points \ci{-25.7}{-22.6}.

\begin{table}[!htb]
\centering\footnotesize
\setlength{\tabcolsep}{3pt}
\begin{tabular}{lrrrr}
\toprule
 & ViT-L & ViT-L & ViT-H & ViT-g \\
 & Released & Scratch & Scratch & Scratch \\
\midrule
\multicolumn{5}{l}{\emph{Prefix followed by}} \\
Nothing & 59.6 & 41.1 & 41.8 & 44.2 \\
Copied prefix & 59.6 & 41.9 & 42.1 & 46.5 \\
Prediction & 59.6 & 40.9 & 40.9 & 44.6 \\
Rescaled prediction & 59.5 & 38.7 & 40.7 & 43.2 \\
Observed future & 73.2 & 50.5 & 49.1 & 56.1 \\
\addlinespace
\multicolumn{5}{l}{\emph{Paired differences (points)}} \\
Prediction $-$ prefix & \shortstack[r]{$-$0.1\\[-1pt]\scriptsize\ci{-0.3}{+0.3}} & \shortstack[r]{$-$0.2\\[-1pt]\scriptsize\ci{-1.2}{+0.9}} & \shortstack[r]{$-$0.9\\[-1pt]\scriptsize\ci{-2.0}{+0.1}} & \shortstack[r]{$+$0.4\\[-1pt]\scriptsize\ci{-0.8}{+1.6}} \\
Observed $-$ prefix & \shortstack[r]{$+$13.6\\[-1pt]\scriptsize\ci{+12.1}{+15.0}} & \shortstack[r]{$+$9.4\\[-1pt]\scriptsize\ci{+7.9}{+10.8}} & \shortstack[r]{$+$7.3\\[-1pt]\scriptsize\ci{+5.8}{+8.7}} & \shortstack[r]{$+$11.9\\[-1pt]\scriptsize\ci{+10.5}{+13.5}} \\
Own $-$ swapped (rescaled) & \shortstack[r]{$+$2.5\\[-1pt]\scriptsize\ci{+1.6}{+3.4}} & \shortstack[r]{$+$12.2\\[-1pt]\scriptsize\ci{+11.0}{+13.4}} & \shortstack[r]{$+$9.7\\[-1pt]\scriptsize\ci{+8.5}{+10.9}} & \shortstack[r]{$+$12.9\\[-1pt]\scriptsize\ci{+11.6}{+14.2}} \\
\addlinespace
\multicolumn{5}{l}{\emph{Continuation alone}} \\
Prediction & 35.2 & 29.0 & 31.5 & 31.9 \\
Observed future & 66.6 & 45.5 & 45.0 & 49.9 \\
\bottomrule
\end{tabular}

\caption{Action recognition with a separate probe trained for each input on SSv2. The
four columns use 10{,}256 training, 1{,}140 stopping and 2{,}849 test videos (two seeds).
Each continuation in this table is the near future only.
Released denotes initialization from the released attentive probe. The first and last
blocks report top-1 accuracy (\%). The middle block gives paired differences in points
and their 95\% intervals over test videos. The swap compares appending the video's own
rescaled prediction with appending another video's.}
\label{tab:probes}
\end{table}

In Table~\ref{tab:probes}, accuracy varies by up to 3.6 points between seeds. The
predictor-minus-prefix differences for the two seeds are $(-0.4,+0.2)$,
$(-0.7,+0.4)$, $(-2.3,+0.6)$ and $(-0.5,+1.3)$ points in column order. Probes trained
from scratch for 30 epochs are weaker than the released probe. On ViT-g, repeating
the prefix improves accuracy by 2.3 points, suggesting sensitivity to probe training.

\finding{Two frozen readers on the prefix followed by a forecast.}
The design and its reading were fixed before the run. Each SSv2 test video gives the
sequence formed by its 1{,}024 prefix tokens and 1{,}024 tokens for the near segment
(jointly encoded targets), the token grid the full-clip readers expect. Only the second
half changes between candidates. The attentive probe is the released SSv2 probe; the
linear head is fitted with the calibration videos' labels on the mean token of the prefix
followed by the observed future, then frozen. The token ridge is that of
Appendix~\ref{app:horizonchecks}; the two low-rank maps have rank 64, and the probe-loss
fit takes its target from the probe's output on the prefix followed by the observed
future (Table~\ref{tab:freaders}). The criterion fixed in advance for a reversal is met:
the fitted map with the lowest token error, the token ridge, has the highest linear-head
accuracy of the seven candidates and lowers attentive-probe accuracy relative to the
copied prefix with an interval that excludes zero. The effects are small, and the ridge's
advantage for the linear head over the copy is within sampling uncertainty. Across the
seven candidates fixed in advance, the Spearman correlation between $R^2$ and accuracy is $-0.21$ for the
attentive probe and $0.00$ for the linear head.

\begin{table}[!htb]
\centering\small
\setlength{\tabcolsep}{4pt}
\begin{tabular}{lrrllll}
\toprule
 & Token & & \multicolumn{2}{c}{Attentive probe (\%)} & \multicolumn{2}{c}{Linear head (\%)} \\
\cmidrule(lr){4-5}\cmidrule(lr){6-7}
Second half of the sequence & error & $R^2$ & top-1 & minus copy & top-1 & minus copy \\
\midrule
Observed near future & 0.00 & +1.00 & 68.1 &  & 30.0 &  \\
\addlinespace
Copied prefix & 1.00 & $-$0.58 & 52.2 &  & 24.6 &  \\
Constant & 0.63 & +0.00 & 52.1 & $-$0.2 {\scriptsize[$-$0.6, +0.3]} & 22.1 & $-$2.5 {\scriptsize[$-$3.4, $-$1.6]} \\
V-JEPA~2 predictor & 0.70 & $-$0.10 & 49.8 & $-$2.4 {\scriptsize[$-$3.2, $-$1.6]} & 21.4 & $-$3.2 {\scriptsize[$-$4.2, $-$2.3]} \\
V-JEPA~2 predictor, rescaled & 0.86 & $-$0.35 & 51.8 & $-$0.5 {\scriptsize[$-$1.2, +0.3]} & 20.7 & $-$3.9 {\scriptsize[$-$4.9, $-$2.9]} \\
Token ridge & 0.58 & +0.08 & 51.5 & $-$0.7 {\scriptsize[$-$1.3, $-$0.1]} & 24.9 & +0.3 {\scriptsize[$-$0.5, +1.1]} \\
Low-rank map, token error & 0.95 & $-$0.50 & 52.2 & +0.0 {\scriptsize[$-$0.4, +0.4]} & 24.4 & $-$0.2 {\scriptsize[$-$0.9, +0.5]} \\
Low-rank map, probe's loss & 1.01 & $-$0.59 & 51.0 & $-$1.2 {\scriptsize[$-$2.3, $-$0.1]} & 24.1 & $-$0.5 {\scriptsize[$-$1.4, +0.3]} \\
\addlinespace
Prefix + mean shift & 0.97 & $-$0.54 & 52.4 & +0.2 {\scriptsize[$-$0.5, +0.8]} & 24.3 & $-$0.3 {\scriptsize[$-$0.9, +0.4]} \\
\bottomrule
\end{tabular}

\caption{Two frozen readers on SSv2 sequences formed by the prefix and one candidate for
the near segment (3{,}550 test videos; top-1 over 174 classes). Token error is squared
error on the second half relative to the copied prefix; $R^2$ is against the observed
future tokens. Differences from the copied prefix are paired over videos. The seven
candidates fixed in advance are the rows from the copied prefix to the probe-loss map; the
prefix plus mean shift, the starting point of the fitted maps, is scored in addition.}
\label{tab:freaders}
\end{table}

\finding{Action recognition from forecast embeddings.}
On SSv2, we fit a linear head to the mean token of the observed future in calibration
videos and then freeze it. On the true near and far futures, top-1 accuracy is 29.9\%
and 28.0\%, respectively. A ridge fitted on unlabeled prefix/future pairs gives the
lowest error and the highest accuracy among the forecasts at both horizons
(22.2\% near, 19.6\% far), exceeding the rescaled predictor by 4.9 points \ci{+3.8}{+6.0}
and 1.7 points \ci{+0.6}{+2.8}. Copying the prefix gives 19.8\% and 15.6\%, and adding
the mean shift gives 19.7\% and 16.2\%.

The unscaled V-JEPA~2 predictor gives 6.3\% and 6.8\%. Rescaling increases these
values to 17.3\% and 17.9\%, although near-future $R^2$ decreases from $-0.51$ to
$-1.43$. Across candidates, Spearman correlations between $R^2$ and accuracy are
$+0.77$ near and $+0.43$ far. At the far horizon the rescaled predictor has the
largest error yet exceeds the prefix by 2.3 points \ci{+1.2}{+3.5}. Retraining the
head directly on the prefix with all labels gives 23.3\% and 23.7\%, exceeding the
ridge at both horizons. Against the rescaled predictor, the ridge gains 4.9 points
\ci{+3.8}{+6.0} near and 1.7 \ci{+0.6}{+2.8} far.

For DINO-Foresight on SSv2, we train attentive probes from scratch on last-layer
features pooled over $2\times2$ patches (11{,}390 training videos, 3{,}164 test videos,
two seeds). Accuracy is 23.7\% with four context frames, 23.8\% with the context
repeated, 23.5\% with predictions appended, 23.3\% with rescaled predictions appended,
and 27.7\% with observed frames appended. The predicted-future gain relative to the
context is $-0.2$ points \ci{-1.1}{+0.7}. With future frames alone, predictions give
20.3\% ($-3.3$ points against context \ci{-4.4}{-2.3}) and observations give 24.9\%.
Substituting another video's frames reduces accuracy by 12.4 points for predicted
continuations and by 12.5 for repeated context, so sensitivity to a swap does not show
that the probe uses forecast-specific information. At one second, rescaling increases
relative error from 0.85 to 0.93 and cross-video retrieval by 0.7 points \ci{+0.4}{+0.9}.

\subsection{Predictor training with temporal-margin and variance penalties}
\label{app:modified-loss}

\finding{Objective.}
Let $\mathcal{L}_{\text{base}}$ denote each predictor's native loss: SmoothL1 on
1{,}152-dimensional PCA features for DINO-Foresight, and L1 on per-token
channel-normalized targets with 1{,}024 channels for V-JEPA~2.
With $d(u,v)$ the corresponding per-token distance before averaging over tokens
and batch, we write $\mathcal{M}(\hat{y},y,r)$ for the proportional-margin hinge of
$\mathcal{L}_{\text{margin}}$ (Section~\ref{sec:horizons}) against a reference token $r$. For static tokens with $y=r$, both the proportional margin and the hinge are zero.

For DINO-Foresight,
$\mathcal{L}_{\text{margin}}=\mathcal{M}(\hat{y},y,c_{\text{last}})$,
where $c_{\text{last}}$ is the token at the same spatial location in the last
context frame. For V-JEPA~2, which predicts near and far segments jointly from
target positions, $\mathcal{L}_{\text{margin}}$ is the mean of the four
combinations of two references and two horizons: for each
$h\in\{\text{near},\text{far}\}$, we evaluate
$\mathcal{M}(\hat{y}_h,y_h^{\text{LN}},r)$ against both the layer-normalized
prefix token $c_{\text{pref}}^{\text{LN}}$ and the other horizon's target
$y_{\neg h}^{\text{LN}}$. Here $\neg h$ denotes the horizon other than $h$.

For DINO-Foresight, $\mathcal{L}_{\text{var}}$ averages
\[
\bigl[\operatorname{sg}[\sigma(y)]-\sigma(\hat{y})\bigr]_+
\]
over feature dimensions, where $\sigma$ is the per-dimension standard deviation
across all flattened target tokens in the global batch of 64 clips.
Because V-JEPA~2's target tokens are already normalized across channels within
each token, spread across channels within a token cannot detect collapse toward
a position-specific constant. For V-JEPA~2, we instead compute standard deviations
across the 64 videos in the global batch separately at each token position and
channel, and average the resulting one-sided hinges, as in VICReg \citep{bardes2022vicreg}, over positions, channels
and both horizons.

Both model families use
\begin{equation}
\label{eq:modified-predictor-loss}
\mathcal{L}
=\mathcal{L}_{\text{base}}
+0.5\,\mathcal{L}_{\text{margin}}
+0.1\,\mathcal{L}_{\text{var}}
\end{equation}
in the modified arm, and $\mathcal{L}=\mathcal{L}_{\text{base}}$ in the native
baseline arm.

\finding{Splits and optimization.}
DINO-Foresight runs use the same 8{,}265 SSv2 and 3{,}874 Diving48 training clips,
architecture and 37{,}000-step schedule at global batch size 64 as
Table~\ref{tab:dinof}.
For V-JEPA~2 (ViT-L, encoder frozen), we fine-tune the released predictor for
12{,}000 steps at global batch size 64 (AdamW, peak learning rate
$5\times10^{-5}$, 500-step warmup, cosine decay) on 3{,}487 Diving48 and
6{,}398 SSv2 unlabeled official training clips with at least 32 frames,
with a further 387 and 711 clips held out for validation. Neither training
manifest overlaps its dataset's V-JEPA~2 test or calibration videos. Evaluation uses 3{,}016 Diving48 and
3{,}550 SSv2 test videos.
All baseline and modified arms are evaluated on identical hardware and test
manifests; paired intervals use 2{,}000 bootstrap draws over test videos.
For DINO-Foresight, the modified loss improves mean within-video retrieval
and reduces mean all-test retrieval on both datasets (Table~\ref{tab:dinof-ft}).
The ordered video lists of the earlier DINO-Foresight evaluation were not kept, so the test
and calibration sets of these runs were reconstructed from the official metadata. The
reconstruction has the same number of test videos and matches the earlier controls to about
0.5 points; the step-specific constant, for instance, gives 37.5\% at step six here and
38.0\% in Table~\ref{tab:dinofsteps}.

\begin{table}[!htb]
\centering\small
\begin{tabular}{@{}lllrrr@{}}
\toprule
Dataset & Horizon & Training loss & Relative SmoothL1 & Within-video (\%) & All-test (\%) \\
\midrule
Diving48 & Mean 1--6 & Native & 0.730 & 50.8 & 53.6 \\
 &  & Modified & 0.778 & 55.2 & 51.5 \\
\addlinespace
Diving48 & 6 & Native & 0.770 & 35.3 & 23.1 \\
 &  & Modified & 0.820 & 53.7 & 21.9 \\
\addlinespace
SSv2 & Mean 1--6 & Native & 0.839 & 17.2 & 95.5 \\
 &  & Modified & 0.897 & 20.9 & 94.4 \\
\bottomrule
\end{tabular}

\caption{DINO-Foresight at step 37{,}000 on 979 Diving48 and 3{,}955 SSv2 test videos.
At each horizon, relative SmoothL1 is the predictor's error divided by the error
from holding the last observed frame. Six-step means weight all horizons equally.}
\label{tab:dinof-ft}
\end{table}

The frozen column of Table~\ref{tab:vjepa-ft} recomputes the released predictor on the
hardware used for fine-tuning; its values differ from Table~\ref{tab:within} and
Section~\ref{sec:future} by at most one point (all-test retrieval on SSv2, 64.0\% against
65.0\%).

\begin{table}[!htb]
\centering\small
\begingroup%
\setlength{\tabcolsep}{3pt}%
\begin{tabular*}{\linewidth}{@{\extracolsep{\fill}}lrrrrr@{}}
\toprule
& & \multicolumn{2}{c}{Fine-tuned} & \multicolumn{2}{c@{}}{Modified $-$ native} \\
\cmidrule(lr){3-4}\cmidrule(l){5-6}
Measurement & Frozen & Native & Modified & Change & 95\% CI \\
\midrule
\multicolumn{6}{@{}l}{\textit{Diving48}} \\
Joint relative L1 error & 0.736 & 0.687 & 0.715 & $+0.028$ & $[+0.027, +0.028]$ \\
Joint five-way retrieval, L1 (\%) & 30.7 & 51.8 & 51.4 & $-0.3$ & $[-1.5, +0.8]$ \\
Joint all-test retrieval, L1 (\%) & 3.3 & 29.2 & 28.9 & $-0.3$ & $[-1.2, +0.6]$ \\
Separate within-video, L1 (\%) & 51.9 & 96.3 & 97.9 & $+1.6$ & $[+1.2, +2.0]$ \\
Separate within-video, cosine (\%) & 54.5 & 90.5 & 94.8 & $+4.3$ & $[+3.7, +5.0]$ \\
Separate cosine: same segment (\%) & 90.8 & 19.1 & 10.2 & $-8.9$ & $[-10.1, -7.7]$ \\
Separate cosine: both right (\%) & 9.1 & 80.9 & 89.7 & $+8.8$ & $[+7.6, +10.0]$ \\
\addlinespace[3pt]
\multicolumn{6}{@{}l}{\textit{SSv2}} \\
Joint relative L1 error & 0.757 & 0.741 & 0.777 & $+0.036$ & $[+0.036, +0.037]$ \\
Joint five-way retrieval, L1 (\%) & 86.6 & 91.9 & 92.7 & $+0.8$ & $[+0.3, +1.3]$ \\
Joint all-test retrieval, L1 (\%) & 64.0 & 83.5 & 85.7 & $+2.2$ & $[+1.5, +2.9]$ \\
Separate within-video, L1 (\%) & 49.9 & 62.9 & 66.1 & $+3.2$ & $[+2.4, +4.0]$ \\
Separate within-video, cosine (\%) & 49.8 & 57.9 & 60.5 & $+2.6$ & $[+1.8, +3.3]$ \\
Separate cosine: same segment (\%) & 95.8 & 78.9 & 72.6 & $-6.3$ & $[-7.7, -4.8]$ \\
Separate cosine: both right (\%) & 1.9 & 18.5 & 24.2 & $+5.7$ & $[+4.5, +7.0]$ \\
\addlinespace[3pt]
\multicolumn{6}{@{}l}{\textit{SSv2 readers}} \\
Frozen attentive, near only, raw (\%) & 1.5 & 5.0 & 7.5 & $+2.5$ & $[+1.7, +3.3]$ \\
Frozen linear, near only, raw (\%) & 5.5 & 9.0 & 12.7 & $+3.7$ & $[+2.9, +4.5]$ \\
Refit attentive, near only, raw (\%) & 24.6 & 34.3 & 34.3 & $+0.0$ & $[-1.0, +1.0]$ \\
Refit attentive, prefix + two, raw (\%) & 56.0 & 56.3 & 56.1 & $-0.2$ & $[-0.7, +0.3]$ \\
Refit rescaled: own $-$ swapped (points) & 2.6 & 11.8 & 13.8 & $+2.0$ & $[+0.9, +3.1]$ \\
\bottomrule
\end{tabular*}%
\endgroup%

\caption{V-JEPA~2 ViT-L predictor fine-tuning on Diving48 (3{,}016 test videos)
and SSv2 (3{,}550 test videos; 3{,}195 labeled calibration videos and three seeds
for refitted probes), evaluated on the same hardware across all three columns.}
\label{tab:vjepa-ft}
\end{table}

\finding{Seed replication.}
We repeat both comparisons on each dataset with
three training seeds per arm, on different hardware from the runs of Tables~\ref{tab:dinof-ft}
and~\ref{tab:vjepa-ft}, with the same manifests, schedule and evaluation. The runs, the primary
measurement (within-video retrieval: L1 for V-JEPA~2, the six-step mean for DINO-Foresight), the
divergence rule and the reading were fixed before any run (\texttt{CRITERIA.md} in the release, dated 9 December 2026).
No V-JEPA~2 run and no DINO-Foresight run on SSv2 diverged. For DINO-Foresight on Diving48, the native-loss run with the first seed (the default one, 123) diverged
(all-test retrieval at step one 0.5\%, against 50\% required; mean within-video retrieval 16.5\%),
while the modified-loss run with that seed reached 55.2\%; as the rule prescribes, that seed was
replaced in both arms by the next unused one on that dataset. Seed numbers in Table~\ref{tab:seeds} refer to these new
runs and do not reproduce the runs of Table~\ref{tab:traj} with the same seed: training is not
deterministic across machines and GPU layouts (seed 1 diverged there and is healthy here; the
default seed was healthy there and diverged here). In every remaining seed of all four comparisons the modified loss raises both
relative error and within-video retrieval (Table~\ref{tab:seeds}). Its change in
DINO-Foresight's all-test retrieval is within the variation between seeds on Diving48 and a decrease of 1.1 points \ci{-1.9}{-0.2} on SSv2; Section~\ref{sec:horizons}
and Table~\ref{tab:modified-loss} report these three-seed means. The single DINO-Foresight run on SSv2 in Table~\ref{tab:dinof-ft} gives changes of $+0.058$ in error and $+3.8$ points in within-video retrieval, against seed means of $+0.054$ and $+3.9$. The single V-JEPA~2 run of
Table~\ref{tab:vjepa-ft} lies within 1.2 points of the seed means on every arm value of Table~\ref{tab:seeds}; the largest
difference is within-video L1 retrieval on SSv2, where its native arm (62.9\%) lies below all three seeds
(63.7--64.6\%), so that its gain of 3.2 points exceeds their mean of 1.8. The reader rows of
Table~\ref{tab:vjepa-ft} use that single run.

\begin{table}[!htb]
\centering\small
\begingroup%
\setlength{\tabcolsep}{1.7pt}%
\begin{tabular*}{\linewidth}{@{\extracolsep{\fill}}lrrrrrrr@{}}
\toprule
& \multicolumn{2}{c}{Mean of three seeds} & \multicolumn{5}{c@{}}{Modified $-$ native} \\
\cmidrule(lr){2-3}\cmidrule(l){4-8}
Measurement & Native & Modified & \multicolumn{3}{c}{Per seed} & Mean & 95\% CI \\
\midrule
\multicolumn{8}{@{}l}{\textit{V-JEPA~2, Diving48 (seeds 0, 1, 2)}} \\
Relative L1 error & 0.6874 & 0.7147 & $+0.0273$ & $+0.0274$ & $+0.0272$ & $+0.0273$ & $[+0.0271, +0.0275]$ \\
All-test retrieval, L1 (\%) & 29.3 & 29.4 & $+0.3$ & $+0.3$ & $-0.5$ & $+0.0$ & $[-1.1, +1.2]$ \\
Within-video, L1 (\%) & 96.3 & 97.7 & $+1.5$ & $+1.5$ & $+1.5$ & $+1.5$ & $[+1.4, +1.6]$ \\
Within-video, cosine (\%) & 90.5 & 94.8 & $+3.9$ & $+4.4$ & $+4.6$ & $+4.3$ & $[+3.5, +5.2]$ \\
Same segment, cosine (\%) & 18.9 & 10.1 & $-8.0$ & $-8.9$ & $-9.5$ & $-8.8$ & $[-10.6, -7.0]$ \\
Both right, cosine (\%) & 81.1 & 89.8 & $+8.0$ & $+8.9$ & $+9.4$ & $+8.7$ & $[+7.0, +10.5]$ \\
\addlinespace[3pt]
\multicolumn{8}{@{}l}{\textit{V-JEPA~2, SSv2 (seeds 0, 1, 2)}} \\
Relative L1 error & 0.7415 & 0.7783 & $+0.0369$ & $+0.0372$ & $+0.0365$ & $+0.0369$ & $[+0.0361, +0.0377]$ \\
All-test retrieval, L1 (\%) & 83.5 & 85.7 & $+2.3$ & $+2.0$ & $+2.3$ & $+2.2$ & $[+1.7, +2.7]$ \\
Within-video, L1 (\%) & 64.1 & 65.9 & $+1.5$ & $+1.5$ & $+2.3$ & $+1.8$ & $[+0.7, +2.9]$ \\
Within-video, cosine (\%) & 58.2 & 59.9 & $+1.8$ & $+1.8$ & $+1.4$ & $+1.7$ & $[+1.0, +2.3]$ \\
Same segment, cosine (\%) & 78.6 & 73.5 & $-4.3$ & $-6.1$ & $-4.8$ & $-5.1$ & $[-7.4, -2.8]$ \\
Both right, cosine (\%) & 18.9 & 23.1 & $+4.0$ & $+4.9$ & $+3.8$ & $+4.2$ & $[+2.7, +5.7]$ \\
\addlinespace[3pt]
\multicolumn{8}{@{}l}{\textit{DINO-Foresight, Diving48 (seeds 1, 2, 3)}} \\
Relative SmoothL1 error & 0.7301 & 0.7780 & $+0.0459$ & $+0.0471$ & $+0.0506$ & $+0.0479$ & $[+0.0418, +0.0540]$ \\
All-test, tokens (\%) & 52.6 & 51.7 & $-0.3$ & $-1.7$ & $-0.6$ & $-0.9$ & $[-2.7, +1.0]$ \\
Within-video, six steps (\%) & 49.4 & 54.5 & $+6.7$ & $+3.8$ & $+4.8$ & $+5.1$ & $[+1.4, +8.8]$ \\
Within-video, step six (\%) & 35.9 & 53.3 & $+22.1$ & $+15.6$ & $+14.6$ & $+17.4$ & $[+7.4, +27.5]$ \\
\addlinespace[3pt]
\multicolumn{8}{@{}l}{\textit{DINO-Foresight, SSv2 (seeds 123, 1, 2)}} \\
Relative SmoothL1 error & 0.8399 & 0.8942 & $+0.0593$ & $+0.0623$ & $+0.0412$ & $+0.0543$ & $[+0.0259, +0.0826]$ \\
All-test, tokens (\%) & 95.7 & 94.6 & $-1.2$ & $-0.7$ & $-1.3$ & $-1.1$ & $[-1.9, -0.2]$ \\
Within-video, six steps (\%) & 16.9 & 20.8 & $+4.1$ & $+3.7$ & $+3.9$ & $+3.9$ & $[+3.4, +4.4]$ \\
Within-video, step six (\%) & 0.9 & 6.4 & $+5.8$ & $+4.9$ & $+5.7$ & $+5.5$ & $[+4.3, +6.7]$ \\
\bottomrule
\end{tabular*}%
\endgroup%
\caption{Three seeds per arm. V-JEPA~2 is scored as in Table~\ref{tab:vjepa-ft} (error and
all-test retrieval on jointly encoded targets, the other rows on separately encoded ones),
DINO-Foresight as in Table~\ref{tab:dinof-ft}, with error and all-test retrieval averaged over the six steps. Arm values are means over seeds; the interval is the 95\% $t$
interval of the three per-seed changes.}
\label{tab:seeds}
\end{table}

\section{View repair and frozen readers}
\label{app:pooled}
\subsection{Action recognition from two or more real frames}
\label{app:fullreaders}

\finding{Attentive-probe accuracy with two input frames.}
The encoder receives two frames. We repeat its 256 output tokens along time to match
the full clip's token count. On SSv2, we fit the maps on 2{,}000 unlabeled training
videos and evaluate 174-class top-1 accuracy on 24{,}777 validation videos
(Table~\ref{tab:criteria}). The uncorrected view gives 38.0\%. Among the low-rank maps,
the token-error fit achieves the lowest error and the lowest accuracy (20.8\%).
Removing the rank constraint further reduces error. The token ridge explains
10\% of full-token variance, and accuracy falls to 5.0\%.

Fitting the low-rank map to the probe's loss gives 39.3\% with three closed-form steps
and 44.6\% with gradient descent. The latter exceeds the token-error fit by 23.8 points
\ci{+23.2}{+24.4}. A probe retrained with labels on the completed tokens of the same 2{,}000 videos,
following \citet{nguyen2026predictor}, reaches 43.6\%. Two methods use only the full-view probe's outputs
for supervision: the low-rank map reaches 44.6\%, and a retrained copy of the probe 47.0\%.

On Diving48, the low-rank and unrestricted token-error fits give 9.5\% and 3.9\%,
respectively. Fitting the low-rank map to the probe's loss raises accuracy to 20.9\%,
compared with 14.0\% for the probe retrained with labels (paired gain 7.0 points
\ci{+5.1}{+8.8}).

\begin{table}[!htb]
\centering\small
\setlength{\tabcolsep}{4pt}
\begin{tabular}{lrrrrrr}
\toprule
 & & \multicolumn{3}{c}{One low-rank map, fit on the} & Unrestricted, & \\
\cmidrule(lr){3-5}
Two real frames & No map & token error & loss (steps) & probe's loss & token error & Full clip \\
\midrule
SSv2, attentive probe (\%) & 38.0 & 20.8 & 39.3 & 44.6 & 5.0 & 72.2 \\
\quad closeness ($R^2$) & $-$0.42 & $-$0.30 & $-$0.35 & $-$0.34 & $+$0.10 & 1 \\
\quad linear head (\%) & 9.2 & 9.9 & 9.5 & 9.1 & 11.1 & 16.0 \\
\quad linear head, all labels (\%) & 14.0 & 15.7 & 14.7 & 14.6 & 16.8 & 33.7 \\
Diving48, attentive probe (\%) & 13.5 & 9.5 & 13.9 & 20.9 & 3.9 & 82.3 \\
\quad closeness ($R^2$) & $-$0.93 & $-$0.63 & $-$0.71 & $-$0.70 & 0.00 & 1 \\
\bottomrule
\end{tabular}

\caption{One map, two criteria, on two real frames: top-1 of the released attentive probes
on the official test sets, and how close the map brings the tokens to the full clip's on
calibration videos held out of the fit ($R^2$). The map and the
unlabeled pairs are the same in the three middle columns; only the criterion changes, and
for the probe's loss the solver. The linear heads read the mean of the same tokens (fit on
1{,}800 calibration clips, or on every training clip of the list; their full-clip values are
on held-out training videos).}
\label{tab:criteria}
\end{table}

\finding{The token ridge ranks first for the linear head and last for the attentive probe.}
Figure~\ref{fig:reader-order} shows the two readers on the same corrected tokens. We give
the SSv2 maps of Table~\ref{tab:criteria} to a linear head on the mean token, trained on
1{,}800 labeled full clips. The token ridge, which gives the attentive probe its
lowest accuracy, gives this head its highest: 11.1\%, $+2.0$ points over the uncorrected view \ci{+1.6}{+2.3}. The map fitted to the probe's loss gives no gain
($-0.1$ \ci{-0.3}{+0.2}). Across eight candidates (the uncorrected view, the position shift
and six maps fitted on pairs), the Spearman correlation between $R^2$ and top-1 accuracy is
$+0.74$ for the linear head and $-0.60$ for the attentive probe. A head trained with all
7{,}830 labeled clips of the list (33.7\% on held-out full clips) ranks the maps in a similar
order. The token ridge takes the attentive probe from 38.0\% to 5.0\% and
this head from 14.0\% to 16.8\% ($+2.9$ points \ci{+2.4}{+3.3}; correlation $+0.86$).

On Diving48 with two frames, the linear heads are near the majority-class rate. With eight
frames (Table~\ref{tab:criteria8}), the token ridge lowers the attentive probe from 43.7\% to 14.9\% ($-28.8$ points \ci{-31.4}{-26.2})
and raises the all-label linear head from 7.9\% to 14.8\% ($+7.0$
\ci{+5.1}{+8.7}). On SSv2 with two to fourteen real frames out of sixteen
(Table~\ref{tab:frames}), the ridge costs the attentive probe 26--40 points at every frame
count. The all-label head gains 2.9 and 2.8 points at two and four frames, 0.7 at eight, and
nothing from twelve.
Squared-error regression targets the conditional mean of the full tokens given the
observed tokens, and a linear ridge gives its best linear approximation. A linear head
commutes with taking a mean, so an estimate of the mean tokens is also an estimate of the
mean logits. An attentive probe is nonlinear. Moreover, an estimate of a conditional mean has
less variance than the full tokens the probe encountered during training.

To measure the effect of this variance reduction, we rescale the corrected tokens
to match the full tokens' per-dimension means and standard deviations. On SSv2,
rescaling the token ridge raises attentive-probe accuracy from 5.0\%
to 16.8\%, recovering about a third of the loss relative to the uncorrected view.
Token fit deteriorates ($R^2=-0.32$). Rescaling also raises accuracy for the low-rank
token-error fit (20.8\% to 24.8\%) and for the uncorrected tokens (1.7 points).
On Diving48 the change for the token ridge is small and uncertain
($+0.3$ points \ci{-0.7}{+1.4}). For the SSv2 linear head trained on 1{,}800 clips,
rescaling the token ridge also raises accuracy, from 11.1\% to 11.9\%.
The association among fitted maps therefore need not survive rescaling.

In the two-frame repair experiment, the token ridge changes attentive-probe
accuracy by $-33.1$ points \ci{-33.7}{-32.5}. Relative to the labeled probe on SSv2,
the low-rank probe-loss fit gains 0.9 points \ci{+0.4}{+1.4} and the distilled probe
gains 3.4 points \ci{+2.9}{+3.8}. On Diving48 the low-rank probe-loss fit exceeds the
low-rank token-error fit by 11.4 points \ci{+9.5}{+13.4}.

\finding{Linear head used in Table~\ref{tab:criteria}.}
We fit logistic regression on the mean tokens of 1{,}800 labeled full clips and obtain
16.0\% accuracy on 200 held-out calibration clips. Each correction is evaluated using
the mean of its output tokens. Including a constant in the ranking gives a correlation
between $R^2$ and accuracy of $+0.35$ for the linear head and $-0.70$ for the attentive probe. $R^2$ is one minus the ratio of two sums over held-out clips, positions and dimensions: the squared error of the estimate, and the squared deviation of the full token from its calibration mean at the same position; every $R^2$ value in Table~\ref{tab:criteria} is within $\pm0.03$ under the bootstrap. In Table~\ref{tab:criteria} the $R^2$ values of the low-rank columns differ by 0.034 \ci{0.033}{0.035} and 0.061 \ci{0.059}{0.062}.

\begin{table}[!htb]
\centering\small
\setlength{\tabcolsep}{3pt}
\resizebox{\linewidth}{!}{\begin{tabular}{lrrrrrrr}
\toprule
 & & \multicolumn{3}{c}{One low-rank map, fit on the} & \multicolumn{2}{c}{Unrestricted, token error} & \\
\cmidrule(lr){3-5}\cmidrule(lr){6-7}
Eight real frames & No map & token error & loss (steps) & probe's loss & as it comes & rescaled & Full clip \\
\midrule
SSv2, attentive probe (\%) & 67.4 & 59.3 & 68.6 & 68.9 & 35.6 & 59.3 & 71.8 \\
\quad closeness ($R^2$) & $-$0.24 & $-$0.20 & $-$0.22 & $-$0.23 & $+$0.18 & $-$0.11 & 1 \\
\quad linear head (\%) & 14.0 & 14.3 & 14.2 & 14.3 & 14.5 & 15.1 & 16.0 \\
\quad linear head, all labels (\%) & 22.2 & 22.8 & 22.6 & 22.8 & 22.8 & 23.3 & 33.7 \\
Diving48, attentive probe (\%) & 43.7 & 32.5 & 51.7 & 57.0 & 14.9 & 19.2 & 82.3 \\
\quad closeness ($R^2$) & $-$0.60 & $-$0.48 & $-$0.54 & $-$0.53 & $+$0.07 & $-$0.28 & 1 \\
\quad linear head (\%) & 7.3 & 9.2 & 8.6 & 8.3 & 11.9 & 10.6 & 33.5 \\
\quad linear head, all labels (\%) & 7.9 & 9.6 & 10.2 & 10.1 & 14.8 & 12.9 & 50.4 \\
\bottomrule
\end{tabular}
}
\caption{The comparison of Table~\ref{tab:criteria} with eight real frames instead of
two (SSv2: 8{,}000 validation videos; Diving48: the test set). Rows give top-1 accuracy of
the released attentive probe and of linear heads trained on 1{,}800 calibration clips or on
all training labels, and the $R^2$ of the corrected tokens against the full clip's tokens.
Rescaled: each dimension of the unrestricted map's tokens is matched to the mean and standard
deviation of the full clip's tokens. The linear
heads' full-clip values are measured on held-out training videos, not on the row's test
videos.}
\label{tab:criteria8}
\end{table}

\begin{table}[!htb]
\centering\small
\setlength{\tabcolsep}{4pt}
\resizebox{\linewidth}{!}{\begin{tabular}{rrrrrrrrr}
\toprule
 & & \multicolumn{4}{c}{Attentive probe (\%)} & \multicolumn{3}{c}{Linear head, all labels (\%)} \\
\cmidrule(lr){3-6}\cmidrule(lr){7-9}
Real frames & $R^2$ & no map & closest & difference & rescaled & no map & closest & difference \\
\midrule
2 & 0.10 & 38.0 & 5.0 & $-$33.1 \ci{$-$33.7}{$-$32.5} & 16.8 & 14.0 & 16.8 & +2.9 \ci{+2.4}{+3.3} \\
4 & 0.13 & 55.8 & 16.0 & $-$39.8 \ci{$-$41.0}{$-$38.6} & 41.3 & 19.0 & 21.8 & +2.8 \ci{+2.1}{+3.5} \\
8 & 0.18 & 67.4 & 35.6 & $-$31.9 \ci{$-$33.1}{$-$30.7} & 59.3 & 22.2 & 22.8 & +0.7 \ci{+0.1}{+1.2} \\
12 & 0.22 & 70.6 & 44.3 & $-$26.3 \ci{$-$27.4}{$-$25.1} & 64.0 & 23.2 & 23.5 & +0.3 \ci{$-$0.2}{+0.7} \\
14 & 0.22 & 71.6 & 44.9 & $-$26.7 \ci{$-$27.8}{$-$25.6} & 64.4 & 23.5 & 23.6 & +0.0 \ci{$-$0.4}{+0.4} \\
\bottomrule
\end{tabular}
}
\caption{The closest map (unrestricted, fit on the token error) against no map along the
number of real frames, on SSv2 (24{,}777 test videos at two frames, 8{,}000 elsewhere).
$R^2$: the share of the full clip's token variance the map explains on held-out clips.
Differences are paired over test videos; rescaled as in Table~\ref{tab:criteria8}. The head
fit on 1{,}800 clips gains 2.0 and 1.5 points at two and four frames and loses 0.4
\ci{-0.7}{-0.1} at fourteen.}
\label{tab:frames}
\end{table}

\finding{V-JEPA~2's predictor in the two-frame setting.}
We also ran the predictor in the setting of Fig.~\ref{fig:reader-order} (SSv2, two frames
encoded alone, top-1 over 174 classes, 24{,}777 test videos). The tubelet of the two frames is
kept as context at the middle of the clip and the released predictor fills the other seven
positions; nothing is fitted. The tokens move closer to the full clip's ($R^2$ from $-0.42$
to $-0.17$ on held-out calibration videos), while attentive-probe accuracy falls from 38.1\%
(38.0\% in Fig.~\ref{fig:reader-order}; the clips were encoded again on another GPU for this comparison) to 29.2\% ($-8.8$ points \ci{-9.3}{-8.4}) and the linear head's from 14.0\% to 5.4\%
($-8.6$ points \ci{-9.0}{-8.1}). Rescaling each predicted dimension to the mean and spread
of the full tokens moves the tokens away again ($R^2=-0.47$) and gives 33.9\% and 9.7\%,
still below the uncorrected input for both readers. Two caveats apply. The predictor was not
trained with a context encoded from two frames alone, and its raw outputs differ in scale
from encoder tokens (Section~\ref{sec:future}), which can lower both readers whatever the
token fit.

\subsection{Five-option recognition across thirteen settings}
\label{app:recsettings}

\paragraph{Data.}
We build three five-option action-recognition sets from UCF101 (1{,}200 test videos), SSv2
(1{,}560) and Diving48 (420), each with a disjoint calibration set of similar size. Classes
are grouped five by five by the similarity of their names, and a reader answers with the one
of a video's five it scores highest (chance 20\%). The linear head is a logistic regression
fit with labels on the full calibration clips. Views of 1, 2, 4 and 8 held frames, and on
SSv2 two frames shrunk to 32 pixels, make thirteen \emph{settings}. We also read top-1 among
all classes on the official test sets with the attentive probes on two real frames, with
unlabeled training videos as calibration. Meta released
attentive probes for SSv2 and Diving48; we trained one for UCF101.

\begin{figure}[!htb]
\centering
\includegraphics[width=\linewidth]{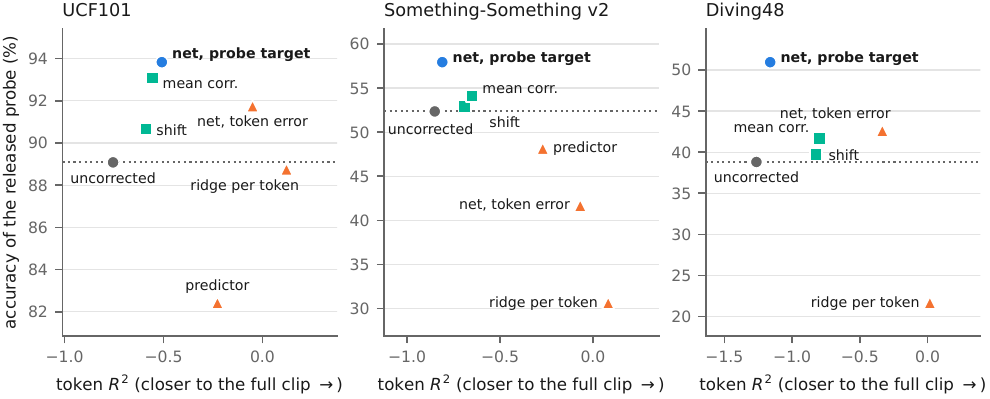}
\caption{Lower token error can reduce attentive-probe accuracy. Each point is a correction of the tokens of a one-frame
view: how close it brings them to the full clip's tokens ($R^2$, to the right is closer)
against the accuracy of the attentive probe. Orange triangles: corrections fit on
the token error. Green squares: one correction added to all tokens. Blue: a network with the
frozen probe's output as its target. Dotted line: the uncorrected view. The predictor was
not run on Diving48.}
\label{fig:closer}
\end{figure}

\finding{Minimizing token error can reduce attentive-probe accuracy.}
Across thirteen settings, the token ridge gives the closest approximation to the
full clip's tokens. It lowers accuracy relative to the uncorrected view in eleven
settings, including drops of 12--26 points on SSv2. Other corrections achieve higher
accuracy in every setting (Table~\ref{tab:ladder}, Fig.~\ref{fig:closer}). Where we also
evaluate V-JEPA~2's missing-frame predictions, they have lower token error than a
mean correction, yet the attentive probe is more accurate on the uncorrected view.

\finding{Effect of the fitting objective at fixed rank.}
We fit the same rank-64 correction to the same calibration pairs under two objectives; both
restrict the output to directions estimated from the probe's gradients. The token-error
objective minimizes squared residuals in that subspace, and the probe objective matches the
probe's output distribution on the full clip. Across the thirteen five-option settings, mean
accuracy is 73.0\% for the token-error fit and 75.9\% for three closed-form steps on the
probe objective (Appendix~\ref{app:closed}). A four-layer transformer fitted to the probe's
output reaches 78.3\% and improves on the uncorrected view in every setting
(Table~\ref{tab:ladder}).

\begin{table}[!htb]
\centering\small
\begin{tabular}{lrll}
\toprule
Correction of the tokens & Probe & Minus uncorrected & Fit \\
\midrule
None (uncorrected view) & 69.0 &  &  \\
\addlinespace\multicolumn{4}{l}{\emph{Fit on the token error}} \\
\quad Token ridge & 58.9 & $-$10.1 {\scriptsize[$-$11.3, $-$8.9]} & closed form \\
\quad Low-rank map, token error & 73.0 & +4.0 {\scriptsize[+3.0, +5.1]} & closed form \\
\quad Network, token error & 69.7 & +0.7 {\scriptsize[$-$0.6, +1.9]} & trained, no labels \\
\addlinespace\multicolumn{4}{l}{\emph{One correction for all tokens}} \\
\quad Position shift & 72.2 & +3.2 {\scriptsize[+2.4, +4.0]} & closed form \\
\quad Mean correction & 73.1 & +4.1 {\scriptsize[+3.2, +5.0]} & closed form \\
\addlinespace\multicolumn{4}{l}{\emph{Fit on the probe's loss}} \\
\quad Low-rank map, probe's loss, one step & 74.1 & +5.1 {\scriptsize[+4.0, +6.3]} & closed form \\
\quad Low-rank map, probe's loss, three steps & 75.9 & +6.9 {\scriptsize[+5.6, +8.1]} & closed form \\
\quad Network, probe target & 78.3 & +9.3 {\scriptsize[+7.9, +10.6]} & trained, no labels \\
\quad Mean correction, then network & 78.5 & +9.5 {\scriptsize[+8.2, +10.7]} & trained, no labels \\
\midrule
Full view & 92.1 & +23.1 {\scriptsize[+21.7, +24.5]} &  \\
\bottomrule
\end{tabular}

\caption{Attentive probes on corrected tokens, averaged over the thirteen
settings (accuracy \%, five options), with the paired 95\% interval of the
difference from the uncorrected view. The low-rank maps are added to the position shift.
V-JEPA~2's predictor was run
on seven of the thirteen settings and is not in the table: 70.8\% there, against 77.1\% for the
uncorrected view on the same seven.}
\label{tab:ladder}
\end{table}

\begin{table}[!htb]
\centering\small
\begin{tabular}{llrr}
\toprule
Dataset & View & Linear head & Attentive probe \\
\midrule
UCF101 & 1 frame & +0.79 & +0.02 \\
UCF101 & 2 frames & +0.83 & $-$0.08 \\
UCF101 & 4 frames & +0.74 & $-$0.18 \\
UCF101 & 8 frames & +0.74 & +0.08 \\
SSv2 & 1 frame & +0.63 & $-$0.55 \\
SSv2 & 2 frames & +0.87 & $-$0.58 \\
SSv2 & 2 frames, 32 px & +0.97 & $-$0.43 \\
SSv2 & 4 frames & +0.64 & $-$0.18 \\
SSv2 & 8 frames & +0.31 & $-$0.59 \\
Diving48 & 1 frame & +0.69 & $-$0.42 \\
Diving48 & 2 frames & +0.78 & $-$0.38 \\
Diving48 & 4 frames & +0.87 & $-$0.33 \\
Diving48 & 8 frames & +0.68 & $-$0.33 \\
\midrule
Mean of the thirteen settings & & +0.73 & $-$0.30 \\
\bottomrule
\end{tabular}

\caption{Spearman's $\rho$ between $R^2$ (how close a correction brings the tokens to the
full clip's) and the accuracy of each reader on the corrected tokens (five options). Both
readers evaluate the same nine corrections in every setting: the uncorrected view and the
first eight corrections of Table~\ref{tab:ladder} (token ridge, low-rank map and network
fit on the token error, position shift, mean correction, low-rank map fit on the probe's
loss with one and three steps, and the network with the probe target). The values come
from the same run as Table~\ref{tab:ladder}.}
\label{tab:readers}
\end{table}

\end{document}